%% file: acuity_arxiv.tex
\documentclass{article} %
\usepackage{iclr2027_conference,times}
\input{math_commands.tex}

\usepackage{hyperref}
\usepackage{url}
\usepackage{graphicx}
\usepackage{wrapfig}
\usepackage{booktabs}
\usepackage{amsmath,amssymb}
\usepackage{xcolor}

\newcommand{\bpb}{bits/byte}
\newcommand{\dqk}{\Delta_{QK}}
\newcommand{\rhoinv}{\rho}
\newcommand{\dlim}{\Lambda}
\newcounter{paperresult}
\newcommand{\paperresult}[3]{\refstepcounter{paperresult}\label{#3}\paragraph{#1~\thepaperresult\ (#2).}}
\newcommand{\siso}{s_{\mathrm{iso}}}

\newcommand{\lean}[1]{\nolinkurl{#1}}
\newcommand{\supp}[1]{Appendix~\ref{#1}}

\newenvironment{revblock}{}{}

\title{\fontsize{16}{20}\selectfont Attention Regulates Resolution, Not Sharpness:\\
A Diffraction Limit for the Softmax Scale}

\author{Meiying Xue \& Yu Wang \\
Shenzhen Institutes of Advanced Technology\\
Chinese Academy of Sciences, Shenzhen, China\\
\texttt{\{my.xue,yu.wang6\}@siat.ac.cn}
\And
Bing Zhou\thanks{Corresponding author.} \\
Cellopus AI\\
Beijing, China\\
\texttt{bzhou@cellopus.com}
}

\hypersetup{pdftitle={Attention Regulates Resolution, Not Sharpness: A Diffraction Limit for the Softmax Scale},
  pdfauthor={Meiying Xue, Yu Wang, Bing Zhou}}

\iclrfinalcopy
\begin{document}

\maketitle
\lhead{Preprint}

\begin{abstract}
Scaled dot-product attention divides its logits by $\sqrt{D}$, a choice made
to preserve variance at initialization. With gain-free normalized queries
and keys, the logits factor exactly into a cosine similarity and an explicit
scale $s$, and the canonical choice becomes $s=\sqrt{D}$. We sweep $s$ on a
logarithmic grid with everything else fixed and find that the loss-optimal
scale does not follow the head dimension. It sits at $s=16$ for 64- and
128-dimensional heads, from 25M to 393M block parameters, across model
shapes, contexts of 512 to 8K tokens and vocabularies of 6 to 32K
tokens, on text and RNA, with one slight exception; by 32K tokens it moves
one step sharper, at both head dimensions alike. The canonical scale
therefore pays a penalty set by the head dimension. The penalty grows
quadratically with the log distance to the optimum, is a fifth of a percent
of the loss at $D=128$ and one percent at $D=64$, does not vanish with model
size (at $D=64$ it is still paid at 864M block parameters), and grows with context, four- to fivefold by 32K tokens. Under
$\sqrt{D}$, a wide network with large heads beats a deep one with small heads
by $2.2$ times the gap between them at the optimal scale, so comparisons
across head sizes mix a scale artifact into architectural capacity. Training
absorbs much of an imposed scale into the learned geometry, and learned
global, per-layer or per-head scales do not outperform the fixed value.
Learnable per-channel gains absorb it entirely and remove the penalty, so the
recommendation is for gain-free normalization. To read where a model sits,
we divide the top-key logit margin by $\ln N$, the threshold at which one key
takes half the attention against $N$ equal competitors. We call that
threshold the diffraction limit, and it is known from normalized-softmax
classification. At the optimum this normalized margin, the resolution, reads
$1.00$ to $1.08$ on 24 text wells. It serves as a one-pass diagnostic rather
than a derivation of 16. Where the scale itself moves, with context or under learned gains,
the margin stays near the threshold: the optimum is fixed more nearly in
resolution than in sharpness, a regularity we measure and do not derive. Setting $s=16$ removes a sweep and makes the head
dimension a nearly free choice between 64 and 128 at 2K tokens.
\end{abstract}

\begin{center}
Code: \url{https://github.com/cellopus/acuity-attention}
\end{center}

\section{Introduction}\label{sec:intro}
Scaled dot-product attention divides every query--key inner product by
$\sqrt{D}$, the square root of the head dimension
\citep{vaswani2017attention}, so that an untrained network's logits have
unit variance under an isotropic assumption. To keep attention logits from
growing without bound \citep{dehghani2023vit22b,wortsman2023smallscale},
modern architectures normalize queries and keys before the inner product
\citep{henry2020qknorm,olmo2025olmo2,qwen2025qwen3}. Without learnable gains
in that normalization, every logit is exactly an explicit scale $s$ times a
cosine similarity, so this one number sets how sharply attention can select.
Yet it stays at the historical default $s=\sqrt{D}$, which ties attainable
sharpness to head size. Optimization could in principle absorb any imposed
scale. Does it, and does $s=\sqrt{D}$ sit at the loss-optimal point for
every head size (\S\ref{sec:question})?

\begin{figure}[t]\centering
  \includegraphics[width=\linewidth]{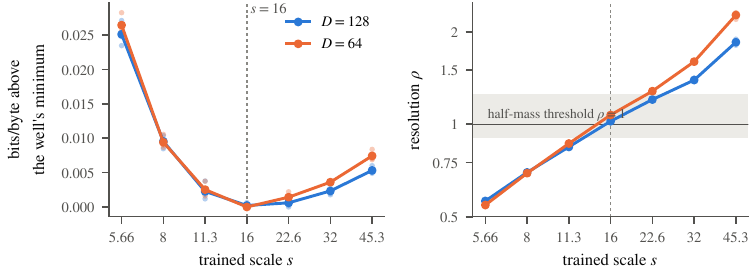}
  \caption{Held-out loss against the attention scale $s$ on text, for 64- and
  128-dimensional heads (the 25M reference model; lines are three-seed means,
  dots single seeds). Left: loss above each curve's minimum. Both curves
  bottom out at $s=16$, although the canonical scale $\sqrt{D}$ moves from $8$
  to $11.3$. Right: the normalized margin $\rhoinv$, the top key's logit margin
  divided by $\ln(T-1)$. The horizontal line is $\rhoinv=1$, where one key
  would take half the attention against equal competitors; the band
  $[0.90, 1.25]$ was registered before the runs.}
  \label{fig:teaser}
\end{figure}

The optimum does not follow the head dimension. Sweeping the scale on a
$\sqrt2$ grid that contains the canonical point, we find the held-out loss
lowest at $s=16$ for both 64- and 128-dimensional heads
(Figure~\ref{fig:teaser}), from 25M to 393M block parameters, across shapes,
contexts of 512 to 8K tokens and vocabularies of 6 to 32K tokens, on
text and RNA, with one exception at most one grid step blurrier. By 32K
tokens it moves one step sharper, at both head dimensions alike. The
canonical scale therefore pays a penalty set by the head dimension, a fifth
of a percent of the loss at $D=128$ and one percent at $D=64$, where it is
still paid at 864M block parameters (\S\ref{sec:constant}). The finding is for gain-free normalization:
learnable per-channel gains absorb the scale and remove the penalty, at an
effective scale that again does not follow the head dimension
(\S\ref{sec:invariant}).

To locate a model relative to this optimum, we use a threshold known from
normalized-softmax classification \citep{wang2018cosface,zhang2019adacos}.
A key against $T-1$ equal competitors takes half the attention exactly when
its logit exceeds theirs by $\ln(T-1)$, the half-mass threshold, which our
title calls the \emph{diffraction limit}. The top key's logit margin divided
by it is the normalized margin $\rhoinv$, the \emph{resolution}; from here
on we use the plain names (Table~\ref{tab:terms}). At the optimum $\rhoinv$
reads $1.00$ to $1.08$ on every text well whose optimum is 16, because the
trained query--key gap does not shrink with the head dimension as the
isotropic prior predicts. That explains why $\sqrt{D}$ is the wrong
default, and it makes the margin a practical guide to the optimal scale
$s^*$: one forward pass reads it, it rises with $s$, and on text a reading
below $0.90$ flags a scale too low for the heads (\S\ref{sec:invariant},
\S\ref{sec:practice}).

A fixed scale also corrects a confounded comparison. Under $\sqrt{D}$ a
wide network with large heads beats an equally sized deep one with small
heads by $2.2$ times the gap between them at the optimal scale, because the
smaller heads pay a larger penalty (\S\ref{sec:practice}).

\begin{revblock}
Our contributions are four. First, the optimum does not follow the head
dimension, and where it moves, at 32K tokens or under learned gains, it
moves alike at both head dimensions (\S\ref{sec:constant}). Second, the
canonical scale pays a head-size penalty, one parameter times the squared
log distance to the optimum, which does not vanish with size, grows with
context and inflates a wide-against-deep comparison $2.2\times$
(\S\ref{sec:cost}, \S\ref{sec:practice}). Third, a practical guide to the
scale: a normalized margin that sits near 1 at the optimum, explains why
$\sqrt{D}$ misses it, and is checked against a dispersion-corrected margin
and a shuffled-key null (\S\ref{sec:invariant}). Fourth, a one-line
default: calibrate on a proxy and freeze, and for gain-free next-token
prediction to 8K tokens, set $s=16$ (\S\ref{sec:practice}).
\end{revblock}

\begin{revblock}
\begin{table}[t]\centering
  \caption{Terms. The optical names in the title are defined once in
  \S\ref{sec:intro}; the text uses the plain names.}
  \label{tab:terms}
  \small\setlength{\tabcolsep}{4pt}
  \begin{tabular}{lll}\toprule
    symbol & plain name (optical name) & meaning \\\midrule
    $s$ & scale & the factor multiplying the query--key cosine \\
    $\sqrt{D}$ & canonical (isotropic) scale & the default; $D$ is the head dimension \\
    $s^*$ & optimal (operating) scale & the grid point of lowest held-out loss \\
    $\dqk$ & query--key gap & top-key cosine minus the competitors' mean cosine \\
    $\ln(T-1)$ & half-mass threshold (diffraction limit) & the margin at which one key takes half the attention \\
    $\rhoinv$ & normalized margin (resolution) & $s\,\dqk/\ln(T-1)$ \\
    penalty & isotropic penalty & loss at $\sqrt{D}$ minus loss at the optimum \\
    \bottomrule
  \end{tabular}
\end{table}
\end{revblock}

\section{Normalization turns a learned magnitude into a fixed scale}\label{sec:question}

\paragraph{The canonical scale reflects an initialization heuristic.}
Scaled dot-product attention computes
$\mathrm{softmax}(QK^{\top}/\sqrt{D})\,V$ for heads of dimension $D$
\citep{vaswani2017attention}: if the elements of queries and keys are
independent with zero mean and unit variance, their inner product has
variance $D$, and dividing by $\sqrt{D}$ gives unit-variance logits at
initialization. Each logit decomposes into magnitudes and a cosine,
\begin{equation}
  \ell_{ij} \;=\; \frac{q_i^{\top}k_j}{\sqrt{D}}
  \;=\; \frac{\|q_i\|\,\|k_j\|}{\sqrt{D}}\,\cos\theta_{ij},
  \label{eq:polar}
\end{equation}
where the prefactor sets how sharply the softmax concentrates on the
winning keys. In unnormalized attention it is learned for every pair and
nothing bounds it, which is why large models normalize queries and keys.

\paragraph{Normalization isolates dynamic range into a single scale.}
Root-mean-square normalization \citep{zhang2019rmsnorm} without learnable
gains maps an input $x$ to $\sqrt{D}\,\hat{x}$, with $\hat{x} = x/\|x\|$.
Applied to queries and keys, the two factors of $\sqrt{D}$ multiply to $D$,
dividing by the conventional $\sqrt{D}$ leaves one of them, and
\eqref{eq:polar} becomes
\begin{equation}
  \mathrm{softmax}\Big(\frac{Q'K'^{\top}}{\sqrt{D}}\Big)
  \;=\; \mathrm{softmax}\big(s\,\hat{Q}\hat{K}^{\top}\big),
  \qquad s=\sqrt{D},
  \label{eq:scale}
\end{equation}
an exact equality (Theorem~\ref{thm:baseline}, \supp{app:theory}) that
rotary position embeddings \citep{su2021roformer} leave intact. The
projections learn directions alone, the prefactor collapses into one global
hyperparameter $s$ set by the designer, and the logits become bounded,
$\ell_{ij} \in [-s, s]$, so $s$ alone sets how far toward hard selection
attention can go. Learnable gains on the normalization
\citep{olmo2025olmo2,qwen2025qwen3} amount to a learned scale starting at
$\sqrt{D}$ (\S\ref{sec:invariant}).

\paragraph{The inherited convention targets a regime discarded by training.}
After normalization, $s = \sqrt{D}$ retains only its original
justification: for unit vectors drawn independently and uniformly from the
sphere, $\operatorname{Var}(\cos\theta) = 1/D$, so $s = \sqrt{D}$ gives
unit-variance logits before training (Theorem~\ref{thm:isotropic}). We call
this the \emph{isotropic scale}, $\siso = \sqrt{D}$. Trained queries and
keys are not uniform on the sphere. Because the scale
multiplies a learned cosine, the network can in principle adjust its
angular geometry to compensate for any imposed $s$. We therefore decouple
the scale from the head dimension, keeping $s = \siso$ as an exact baseline
(\S\ref{sec:method}), and let training answer. A mean-field count suggests
why the head dimension could matter: for one key to take half the attention
against $T-1$ equal competitors its logit must exceed theirs by $\ln(T-1)$,
which at $T = 2\mathrm{K}$ asks for a cosine gap of $0.95$ at $s = 8$ ($D=64$)
against $0.48$ at $16$. The count is an idealization; what training holds
fixed, we measure.

\section{Method and measurement}\label{sec:method}

\paragraph{Decoupled-scale attention.}
We implement attention with an $\ell_2$ normalization prepass on queries and
keys, decoupling the softmax scale $s$ from the head dimension:
\begin{equation}
  \mathrm{Attention}(Q,K,V) \;=\; \mathrm{softmax}\big(s\,\hat{Q}\hat{K}^{\top}\big)\,V,
\end{equation}
where the rows of $\hat{Q}$ and $\hat{K}$ are unit vectors. By
\eqref{eq:scale} this is a change of coordinate, not a new mechanism:
canonical attention on gainless RMS-normalized queries and keys is
identically $s=\siso=\sqrt{D}$, with no added parameters or compute, so
every comparison of scales pairs identical architectures. Unless noted
otherwise, $s$ is one number shared by all layers and heads. Learnable
per-channel gains break the identity, since the effective scale is then $s$
times the mean of $g_q\odot g_k$; we train that case separately
(\S\ref{sec:invariant}, \supp{app:gains}).

\paragraph{Grid, wells and penalties.}
We train otherwise identical models on the logarithmic grid
$s=16\cdot 2^{k/2}$, $k=-3,\dots,3$, from $5.66$ to $45.25$, which contains
$\sqrt{D}$ for $D=32$, $64$ and $128$, and read the held-out loss over 100
batches (at longer contexts, the same number of evaluated positions).
The aim is not to beat $\sqrt{D}$, which a swept hyperparameter routinely
does, but to locate the optimum and see whether it moves. A \emph{well} is
the family trained across the grid with everything else fixed; its argmin
is the \emph{operating scale} $s^*$, resolved to one grid step. The
\emph{isotropic penalty} is the loss the canonical scale pays against the
fixed scale 16,
\begin{equation}
  \Delta\mathcal{L}(D) \;=\; \mathcal{L}(\siso) - \mathcal{L}(16),
  \label{eq:penaltydef}
\end{equation}
what a practitioner gains by switching. On text at 512 to 8K tokens, 16 is the
argmin of every well but three, and in those it sits within a bar of the
argmin; at 32K tokens we also give the penalty against the argmin.

\paragraph{Setup and disclosure.}
Text models are decoder-only transformers with rotary position embeddings
\citep{su2021roformer} and a 32K-token byte-pair vocabulary (K${}=1{,}024$), trained on
ClimbMix \citep{diao2025climb} at a context of 2K tokens and 12 tokens per
parameter\footnote{Counting the output head. Per trunk parameter the
text runs see 13.3 to 20.0 tokens and the RNA runs 11.9. Text and RNA match
tokens per step but not steps (2,520 against 1,920); a rerun of RNA at 2,520
steps leaves the optimum at 16 for $D=128$ on every vocabulary, and the
$D=64$ exception remains (\supp{app:placements}).}. The reference model has 8 layers of width 512 with four heads of
dimension $D=128$ (25M block parameters). RNA models are causal language
models over the spliced transcripts of 16 animal and 16 plant species in
Ensembl \citep{yates2016ensembl,yates2026ensembl}, 12 layers (85M block
parameters) at 11.7 tokens per parameter, over three tokenizations at the
same context. Every family is trained with one recipe at one
version of the code and, where seeds are paired, on the same seeds. The
noise bar of one text cell is $0.0024$~\bpb{}, falling to $0.0017$ for a
two-seed mean and $0.0014$ for three (\supp{app:bars}). Every experiment at
the current commit was pre-registered, its rules and predictions committed
before the first cell ran, and every amendment before the cells it
governs. Two sweeps, a head-dimension ladder and a context scan, come from
an earlier version of the same code on one seed each, were not
pre-registered, and are marked $^\dagger$ (\supp{app:bars}).
\S\ref{sec:invariant} also reads earlier-code checkpoints$^\dagger$
and twelve public checkpoints, observationally, with pre-registered probes.

\section{The optimum does not follow the head dimension}\label{sec:constant}

\paragraph{Stability across head dimensions.}
If the canonical scale identified the operating regime of trained
attention, the optimum would track the head dimension, from $5.66$ at
$D=32$ to $11.3$ at $D=128$. It does not. On text, on three paired seeds,
the loss minimum for $D=64$ lands at $s^*=16$ on all three seeds, and for
$D=128$ at 16 on two and one step sharper on the third
(Table~\ref{tab:headdim} in \supp{app:shapes}). Neither moves toward its
isotropic scale, and a finer grid$^\dagger$ from $D=32$ to 256 finds no
dependence on $D$ while $\sqrt{D}$ runs from $5.66$ to $16$.
We state $s^*=16$ at the resolution of the $\sqrt2$ grid: the claim is not
a universal constant, but an optimum that does not track the head
dimension. The same operating point holds across depth and size, shape,
context to 8K tokens, vocabulary and modality
(Table~\ref{tab:constant} in \supp{app:scale}), with one exception.

\paragraph{Stability across depth, size and shape.}
At $D=128$, from 25M to 393M block parameters (four depths and widths), the
scale 16 beats both adjacent grid points at every size, on one seed above
25M, at 393M by only $0.0004$~\bpb{} over $22.63$ (\supp{app:scale}). At a
matched 50M block parameters, three shapes at two head dimensions on three
seeds give 18 wells, 16 with the optimum at 16 and two one step sharper,
inside a bar.

\paragraph{Context: 16 to 8K tokens, one step sharper by 32K.}
The context scan$^\dagger$ keeps the minimum at 16 from 512 to 2K
tokens. Retrained with only the context changed, on three seeds, the
reference model keeps it at 16 at 8K tokens at both head dimensions, and
within noise of the best on single documents of 8,193 tokens or more. At
32K tokens it moves one step sharper, to $22.63$, at both head
dimensions, and at 64K it stays there ($D=128$, two seeds;
\supp{app:context}). At no context does the optimum follow the head
dimension; what moves it, slowly, is the context.

\paragraph{Stability across vocabularies, and the one exception.}
RNA changes the vocabulary while the corpus, the trunk and the number of
keys stay fixed: single nucleotides, 3-mers and 5-mers give 6, 89 and 1,371
tokens at the same 2K positions. At $D=128$ the optimum is 16 on eight of
nine seeds; the ninth lands one step sharper in a well nearly flat between
16 and $22.63$. The one exception is RNA with $D=64$, where the optimum sits up to one step
blurrier over 3- and 5-mers, at most $0.0018$ bits per base below 16
(Table~\ref{tab:constant}). Even here the fixed 16 beats
$\sqrt{64}$ at every rung on every seed.

\begin{wrapfigure}{r}{0.55\linewidth}\centering\vspace{-10pt}
  \includegraphics[width=\linewidth]{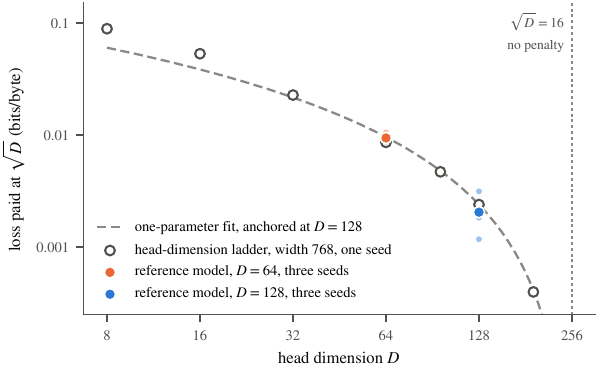}
  \caption{The loss paid at the isotropic scale, $\mathcal{L}(\sqrt{D})-\mathcal{L}(16)$, against the head dimension. Open: the ladder at width 768, one seed$^\dagger$. Dashed: the fit \eqref{eq:penalty} anchored at $D=128$. Filled: the reference model, three seeds.}
  \label{fig:penalty}\vspace{-8pt}
\end{wrapfigure}

\paragraph{A one-parameter scale penalty.}\label{sec:cost}
Because $s^*$ stays put while $\siso=\sqrt{D}$ varies with head size, the
log-distance between them,
\begin{equation}
  \delta(D) \;=\; \ln\frac{s^*}{\sqrt{D}} \;=\; \ln s^* - \tfrac12\ln D,
  \label{eq:delta}
\end{equation}
is set by the head dimension alone. Near its minimum the loss is locally
quadratic in $\ln s$, so the isotropic penalty should be one curvature
parameter $w$ times the squared log-distance:
\begin{equation}
  \mathrm{penalty}(D) \;\approx\; \tfrac12\,w\,\delta(D)^2.
  \label{eq:penalty}
\end{equation}
It vanishes at $D=s^{*2}=256$. On the earlier ladder$^\dagger$, fitting $w$
at $D=128$ alone predicts the penalties at $D=192$, $96$, $64$ and $32$ to
within $10\%$, over a 220-fold range (Figure~\ref{fig:penalty}); below
$D=32$ the well steepens past the parabola.

\paragraph{Narrow heads and long contexts pay more, at every size.}
On text, on three matched seeds, the isotropic scale pays $0.0094$~\bpb{} at
$D=64$ against $0.0021$ at $D=128$, a ratio of $4.6$ against the $4.0$ that
\eqref{eq:penalty} predicts, with the same sign on every seed of text and
RNA. The penalty grows about
$1.5\times$ per doubling of context while the optimum stays at 16, from 512
tokens to 32K, where $\sqrt{64}$ costs $0.044$ (Table~\ref{tab:context}).
Nor does it fade with size: at $D=128$ it is resolved on three seeds
at every size, $0.0016$~\bpb{} pooled from 85M to 393M, and at $D=64$,
after falling from $0.0094$ at 25M, it stays near $0.0065$
(Table~\ref{tab:scale}). One size up, at 864M block parameters on one
seed, $\sqrt{64}$ still costs $0.0052$, inside the range registered
before the run (\supp{app:scale}).

\paragraph{Architectural parity across head dimensions at the optimal scale.}
At the operating scale the choice between $D=64$ and $D=128$ nearly stops
mattering at 2K tokens: the narrow head trails by $0.0000$~\bpb{}
at $s=16$ on three seeds, and by at most $0.0024$, within two bars, at every
other size and shape (\supp{app:shapes}, \supp{app:scale}). The tuned $D=64$ model beats the untuned $D=128$
baseline by $+0.0020$ on every seed, a margin that is entirely the wide
baseline's own penalty: the narrow head is nearly equal, not better.
At longer contexts the narrow head trails at the optimal scale by
$0.002$--$0.007$, but under $\sqrt{D}$ by $0.039$ at 32K tokens, so the
fixed scale removes about nine-tenths of the gap (three seeds,
\supp{app:context}).

\section{The margin at the optimum: a unit and a diagnostic}\label{sec:invariant}

\paragraph{The logit margin and the half-mass threshold.}
For a causal window of $T$ tokens we define
\begin{equation}
  \dlim = \ln(T-1),\qquad
  \dqk = \frac{1}{|Q|}\sum_{i\in Q}\Big(\max_{j\le i}\cos\theta_{ij} - \operatorname{mean}_{j\le i,\,j\ne j^*}\cos\theta_{ij}\Big),\qquad
  \rhoinv = \frac{s\,\dqk}{\dlim},
  \label{eq:rho}
\end{equation}
where $\dlim$, the log of the number of competing keys, is the
half-mass threshold, $\dqk$ the trained query--key gap, averaged over
the queries of the longest row of a batch, and $\rhoinv$ the
normalized margin. Where one key stands a cosine gap $\Delta$ above
$T-1$ equal competitors, its attention weight is
$p_+=1/\big(1+(T-1)e^{-s\Delta}\big)$, so
\begin{equation}
  p_+\ge\tfrac12 \iff \rhoinv\ge 1,
  \qquad
  -\ln p_+ = \operatorname{softplus}\!\big(\dlim\,(1-\rhoinv)\big),
  \label{eq:halfmass}
\end{equation}
the half-mass threshold of Proposition~\ref{prop:halfmass}, with a retrieval
cross-entropy steep below it and flat above. The theorem fixes what the
unit means under equal competitors; where the margin settles is measured,
from the pre-softmax logits of every layer at the model's own trained
scale. The normalized margin is a name for a unit, and we claim no optics
beyond it.

\paragraph{What the margin measures, and what it does not.}
Two controls, run before the paper's first version and reported in \supp{app:margin},
bound the reading. \emph{The dispersion-corrected margin} replaces the
competitors' mean logit by their log-mean-exp at the model's own scale,
exact for any spread. At the optimum of 26 text wells it reads
about three-quarters of $\dlim$, not 1, and the top key takes about a third
of the attention. The correction changes the level, not the regularity: it
varies less across wells than the uncorrected margin. It follows the steep
side of the well on every seed, moving four to six times as far over the
three grid steps below the optimum as over the three above
(Table~\ref{tab:softwell}). Saturating
above, it cannot locate the optimum.
\emph{The shuffled-key null}, keys drawn from another sequence, keeps
about $97\%$ of $\dqk$ on our checkpoints (three seeds) and on public
models. So $\dqk$ measures the spread of query--key cosines, which sets how
concentrated attention is, not the retrieval of a relevant key. The
margin's tie to the loss is therefore empirical guidance for finding the
optimal scale.

\begin{figure}[t]\centering
  \includegraphics[width=0.8\linewidth]{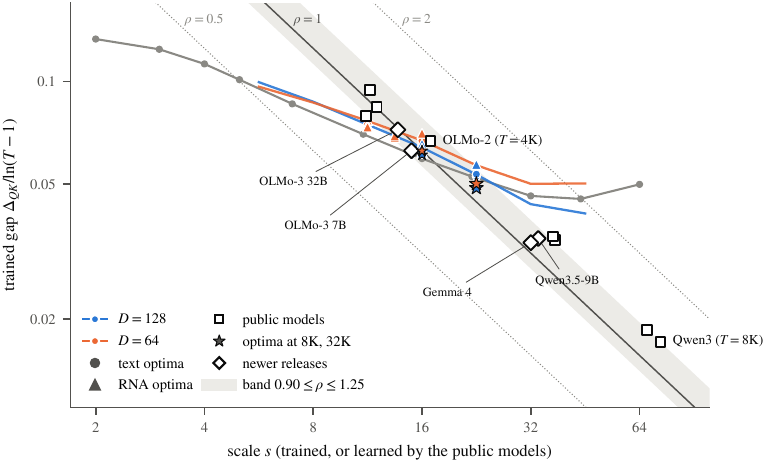}
  \caption{The margin plane: each model is placed by its scale $s$ and its
  trained gap in units of the half-mass threshold, $\dqk/\ln(T-1)=\rhoinv/s$,
  so constant $\rhoinv$ is a diagonal; the line is $\rhoinv=1$ and the strip
  the band $[0.90,1.25]$. The forced-scale sweeps (grey: the
  32-fold text sweep$^\dagger$; colour: the $D=64$ and $D=128$ wells) lie
  between no absorption (horizontal) and full absorption (diagonal). Their
  optima (27 text and 18 RNA wells, coloured by head dimension) collect in
  the band; five RNA optima fall outside it (\supp{app:placements}). Stars:
  the optima at 8K tokens (16) and 32K tokens ($22.63$), both head
  dimensions, three seeds. Public models (observational): the eight read first (squares) at
  the band's edges, four newer releases (diamonds) inside it.}
  \label{fig:margin}
\end{figure}

\paragraph{Training absorbs the scale, so the scale is a coordinate.}
When $s$ is forced over a 32-fold range on a fixed architecture, corpus and
horizon, the learned geometry gives back much of it: the rank correlation
between $s$ and $\dqk$ is $-0.973$ on text$^\dagger$. The give-back is
partial: on the $D=64$ well, as $s$ rises from $5.66$ to $32$, $\rhoinv$
rises only from $0.55$ to $1.61$, roughly as $s^{0.6}$
(Figure~\ref{fig:margin}). The scale is therefore a coordinate, not an
evaluation temperature: freeze a trained model and sweep $s$ at evaluation,
and the loss well re-centres on the scale the model was trained
at, in 11 of 11 cells across three head dimensions (\supp{app:bars}).
The operating scale is a property of the family trained across scales, not
of any one model swept after training.

\paragraph{Operating margins sit at the half-mass threshold.}
At 2K tokens the operating scale puts the top key at or just past the
threshold. Across the 24 text wells whose optimum is 16, at both head dimensions,
three shapes and 25M to 393M block parameters, $\rhoinv^*$ falls within
$[1.00,1.08]$, and the three one step sharper about
$1.2$ (Figure~\ref{fig:margin}). Against the band fixed before the first pre-registered experiment,
$[0.90,1.25]$, every text optimum falls inside, and five of the 18 RNA
optima outside, the narrow-head exception among them
(\supp{app:placements}); the band is asymmetric because the well is, as
\eqref{eq:halfmass} predicts. Public models carry their scale partly in
learned gains, so we read them only observationally. Twelve, at effective
scales from 11 to 73, read $0.89$ to $1.29$, the eight we read first
at the band's edges and four newer releases, by their full-attention layers,
inside it
(\supp{app:placements}). Where the scale is six times larger, as in Qwen3
against OLMo-2, the gap is a third to a half as wide.

\paragraph{Across contexts the optimum moves slowly, and the margin stays near the threshold.}
From 512 to 2K tokens the optimum stays at 16 while $\rhoinv(16)$ drifts
upward as the context shortens, as Proposition~\ref{prop:context} gives
(\supp{app:window}). At 8K tokens $\rhoinv(16)$ stays near $1.0$,
inside the band registered before the run, and the optimum stays at 16. At
32K it falls to the band's lower edge, $0.90$, and the optimum moves to
$22.63$, where it reads about $1.1$ (Figure~\ref{fig:margin},
Table~\ref{tab:context}).

\paragraph{The trained gap follows neither the head nor the vocabulary.}
This is why the optimum does not follow the head dimension. Under the
isotropic prior every cosine statistic shrinks as $1/\sqrt{D}$
(Theorem~\ref{thm:isotropic}), so holding $s\dqk$ at the threshold would
require $s\propto\sqrt{D}$. Trained queries and keys break the prior: at
$s=16$ the gap is about $0.51$ at $D=64$ against $0.49$ at $D=128$, where
the prior predicts the narrow head's gap $41\%$ wider, and an earlier probe
from $D=32$ to $128$ reads a $7\%$ change where the prior predicts a factor
of two (\supp{app:bars}). With the gap pinned, the threshold scale
$\dlim/\dqk$ is the same at every head dimension, and so is the optimum.
Why training pins the gap is open (Conjecture~\ref{conj:gap}). The
theory thus explains why $\sqrt{D}$ is the wrong default, by a distance set
by the head dimension; it does not derive 16, since $\ln 2047/0.49 \approx
15.6$ restates the optimum at which the gap is read. The canonical scale
leaves the margin below the threshold, $0.84$ at $\sqrt{128}$ and $0.70$ at
$\sqrt{64}$, on the steep side of \eqref{eq:halfmass}, where its penalty is
paid. Nor does the gap follow the vocabulary. On the RNA ladder, with 2K
keys at every rung while the vocabulary grows 230-fold, the gap at $s=16$
moves under $5\%$ at $D=128$ and about $10\%$ at $D=64$. The threshold counts
keys, not words, which may be why one scale transfers between data as
different as text and RNA.

\paragraph{Learnable scales and learnable gains.}
Learning $s$ does not remove the need to set it. Because the representations
absorb the scale, little gradient is left along $s$. Given its own
coordinate and schedule, a learnable global scale forgets its
initialization, runs from 8, 16 and 32 at two rates agreeing within $4\%$,
but settles at $s\approx22$, one grid step sharper than the operating scale.
At $D=64$ it settles at $s\approx20$, so even a learned scalar does not
follow the head dimension, and at neither does it improve on fixed 16
(three seeds; \supp{app:learnable}). Per-layer and per-head scales add nothing either
(on the corrected rerun$^\dagger$, $+0.00003$ and $+0.00031$~\bpb{},
three seeds), as Proposition~\ref{prop:shared} expects where the per-layer
optima coincide. Learnable per-channel gains, the form recent
open-weight models use, behave differently. Trained from any $s$ between 8
and 32, shared across heads as in Qwen3, they settle the effective scale $s\,\overline{g_qg_k}$ at
18--23, and the canonical penalty vanishes on three seeds, from $0.0094$ and
$0.0021$ without gains to within a bar of zero (\supp{app:gains}). From
$\sqrt{D}$ the two head dimensions' effective scales end ten percent apart,
where $\sqrt{D}$ is $41\%$ apart, on the sharp side where the learnable
scalar also lands. The recommendation of one fixed scale, set before
training and independent of the head dimension, is therefore for gain-free
normalization.

\section{Practical implications and recipes}\label{sec:practice}

\paragraph{Calibrate on a small proxy, then freeze.}
Because the loss-optimal scale does not move with size, shape, head
dimension or vocabulary, and a learned scale settles elsewhere, it can be
found once on a compact proxy and frozen for the large run. A seven-point sweep at 25M block parameters took about two
hours on two GPUs and returned the operating scale of every larger model we
trained, up to 393M. The proxy must share what the operating scale may
depend on: the objective and its readout, the query--key normalization
(including whether it carries learnable gains), the data domain,
and, beyond 8K tokens, the context. It need not match the parameter
count, shape, head dimension or tokenizer, since re-tokenizing one RNA
corpus 230-fold leaves $s^*=16$.

\paragraph{Default constant for next-token prediction.}
For transformers with gain-free normalized queries and keys trained by
next-token prediction, the proxy sweep returns $s^*=16$ on text and on RNA,
with the one exception above, so it can be skipped: set $s=16$, and neither
sweep it nor learn a single scale in its place. Under unit $\ell_2$
normalization set the scale to $16$; under gainless RMSNorm, where the inner
products equal $D\cos\theta$, multiply by $16/D$ in place of $1/\sqrt{D}$.
The default carries the scope of the results behind it: head dimensions 64
and 128, 25M to 393M block parameters (at $D=64$, 16 still beats
$\sqrt{64}$ at 864M), contexts of 512 to 8K tokens
(beyond 2K at 25M only), vocabularies of 6 to 32K tokens, two
modalities, and normalization without learnable per-channel gains. The
gain is the isotropic penalty removed, a fifth of a percent of the loss at
$D=128$ and one percent at $D=64$. We do not argue for
replacing the default on the $D=128$ improvement alone; the case rests on
the change being free, removing a sweep, and making the head dimension a
nearly free choice between 64 and 128 at 2K tokens. Longer contexts,
beyond this scope, call for a sweep of the proxy at the target context: at
32K tokens it returns $22.63$, though 16 still recovers 83--94\% of the
isotropic penalty (\supp{app:context}). With learnable per-channel gains,
the gains set the scale, and $\sqrt{D}$ costs nothing (\supp{app:gains}).
For a readout that pools over keys, or a new domain, sweep once. In every
case, read $\rhoinv$ at the chosen scale on one forward pass: on text, a
reading below $0.90$ flags a scale too low for the heads
(\supp{app:diagnostic}).

\begin{figure}[t]\centering
  \includegraphics[width=0.7\linewidth]{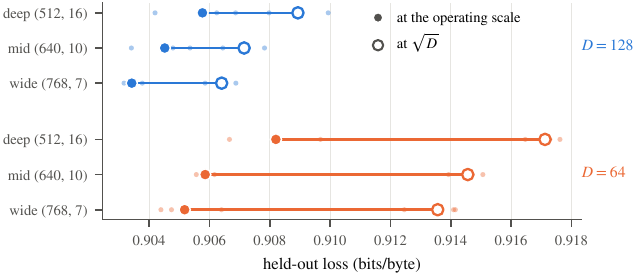}
  \caption{Width against depth at 50M block parameters: held-out loss at the operating scale (filled) and at $\sqrt{D}$ (open), three seeds. Within a head dimension $\sqrt{D}$ moves every shape alike; across head dimensions it widens the wide/128 against deep/64 gap from $0.0048$ to $0.0107$~\bpb{}.}
  \label{fig:shapes}
\end{figure}

\paragraph{Isolating the shape effect in architectural comparisons.}
Width against depth at a matched budget is conventionally compared at the
isotropic scale, where the ties between width, head count and head dimension
give each arm its own head size. Three shapes at 50M block parameters,
$(512,16)$, $(640,10)$ and $(768,7)$, at both head dimensions on the full
grid and three seeds, lie within two bars at the operating scale, and a seed
moves an arm's whole well by up to $0.003$~\bpb{}, so we make no finer
pairwise shape claim (\supp{app:shapes}).
Within one head dimension the isotropic penalty is nearly uniform across
depth, so the shapes keep their order. The distortion arises in the
comparison a practitioner meets, a deep model with narrow heads against a
wide model with broad heads: under the canonical scale the wide/128 model's
lead over the deep/64 model is $2.2$ times its lead at the operating scale
on the three-seed means, and at least $1.7$ times on every seed
(Figure~\ref{fig:shapes}). The excess is the difference between the two
arms' isotropic penalties, as large as the shape effect itself. The same
head-size term grows fivefold from 2K to 32K tokens on the reference
model (\supp{app:context}). With the scale decoupled, every shape reaches its
optimum at the same fixed scale, and width-versus-depth comparisons no
longer inherit a head-size term from $\sqrt{D}$; we did not rerun the
shape ladder at long context or with gains.

\section{Related work}\label{sec:related}

\paragraph{Attention scaling rules.}
Scaled dot-product attention divides by $\sqrt{D}$ so that the logits of
independent, unit-variance queries and keys have unit variance
\citep{vaswani2017attention}, our isotropic scale; the maximal-update
parameterization divides by $D$ so that hyperparameters transfer across
width \citep{yang2021tp5}. Both tie the scale to the head dimension. Under
query--key normalization we find the loss-optimal scale tied to neither,
and we do not test the maximal-update rule.

\paragraph{The threshold in normalized-softmax classification.}
The scale problem and its threshold were met first in face recognition,
with a normalized softmax over classes. \citet{wang2017normface} show that the normalized softmax loss is
bounded below unless the cosines are scaled; \citet{wang2018cosface} bound
the scale from below (their Eq.~15), a bound that at a target posterior of
$\tfrac12$ is our half-mass threshold with classes as competitors;
\citet{deng2019arcface} fix $s=64$; and \citet{zhang2019adacos} set
$s=\ln(C-1)/\cos(\pi/4)$, with a dynamic variant that uses the measured sum
over competitors, our dispersion correction. Our contribution is not the
threshold but the measurement under attention, where the competitors are
keys and training sets the gap: applied to 2,047 keys the fixed rule of
\citet{zhang2019adacos} gives $10.8$, against the measured 16, because
trained gaps sit near $0.5$, not at $\cos(\pi/4)\approx0.71$.

\paragraph{Query--key normalization and learned scales.}
\citet{henry2020qknorm} apply $\ell_2$ normalization per head and replace
$1/\sqrt{D}$ by a learnable scalar initialized by a sequence-length rule
($\log_2(T^2-T)\approx22$ at 2K tokens, near where our learnable
scalar settles). \citet{dehghani2023vit22b} normalize queries and keys
against logit growth at 22B parameters, an instability
\citet{wortsman2023smallscale} reproduce at small scale. Variants divide a
cosine by a learnable per-head temperature \citep{liu2022swinv2} or
normalize with trainable per-head factors at the isotropic scale
\citep{loshchilov2024ngpt}, and recent open-weight models normalize with
learnable per-channel gains \citep{olmo2025olmo2,qwen2025qwen3}. Prior work
keeps the isotropic scale or learns one. We find that a learned scalar
does not find the operating scale, while learned per-channel gains absorb it
and remove the isotropic penalty at an effective scale that again does not
follow the head dimension (\S\ref{sec:invariant}).

\paragraph{Selectivity, context scaling and model shape.}
\citet{zhai2023entropy} tie training instability to collapsing attention
entropy, attention that is too sharp; \citet{chiang2022overcoming} and
\citet{nakanishi2025ssmax} multiply the logits by the log of the number of
keys against attention that is too flat over long contexts. Our threshold
carries the same logarithm, in the margin rather than the scale. Our
32K-token optimum is about what scaling 16 by the log of the number of
keys gives, $16\ln 32767/\ln 2047\approx21.8$, nearest $22.63$, and $18.9$ at
8K, nearest 16, a post-hoc reading. Fixed before a run at 64K tokens,
the rule then predicted its optimum: $23.3$, nearest $22.63$
(\supp{app:context}). Scaling
laws find shape a weak effect at a fixed parameter count
\citep{kaplan2020scaling} and size models and data together
\citep{hoffmann2022chinchilla}; later work finds shape matters for deep and
narrow models \citep{tay2022scale,liu2024mobilellm}, and
\citet{bhojanapalli2020lowrank} argue that tying head size to width over the
head count creates a low-rank bottleneck. These studies use unnormalized
attention, where the effective scale is learned with the lengths of queries
and keys; the head-size term we measure applies where queries and keys are
normalized without gains and the scale is $\sqrt{D}$.

\section{Limitations}\label{sec:limits}

\paragraph{Explicit boundaries of our claims.}
Five negative claims are explicit. \emph{Training does not choose the
operating scale}: a learnable scale settles one grid step sharper
(\S\ref{sec:invariant}), as do learnable per-channel gains, and the
operating scale is a property of the family of fixed-scale models.
\emph{Shapes are not interchangeable}: the seed swing sets a floor of about
$0.003$~\bpb{} on any pairwise shape claim. \emph{The normalized margin is a unit and a diagnostic, not a
conservation law}: it drifts across contexts, and we do not explain the
size of the drift.
\emph{The constant is not context-free}: at 32K tokens the optimum
moves one step sharper at both head dimensions, so 16 is the default to
8K tokens. \emph{The default assumes gain-free normalization}: with
learnable per-channel gains the isotropic scale costs nothing.

\paragraph{Scale, seeds, resolution and RNA.}
Our sweeps top out at 393M block parameters. Above them we trained one
pair, $\sqrt{64}$ against 16 at 864M on one seed, which compares two
scales and does not locate the optimum. The evidence uses one corpus per
modality, with the text runs above 50M on one seed except the
$\sqrt{D}$-against-16 pairs, which have three (two at 201M for $D=64$).
At $D=128$ the penalty is resolved pooled over 85M to 393M (nine gaps,
three seeds), and at $D=64$ at every size. Contexts beyond 2K tokens were
trained at 25M only, on three seeds (two at 64K). The
public-model reading is observational, and a public model's effective
scale is partly a property of its gains. Every operating scale is resolved
to the $\sqrt2$ grid (\supp{app:placements}). The penalty is a one-parameter fit with no mechanism, and its size at
$D=128$, $0.002$~\bpb{}, is not our reason to adopt the fixed scale; the
head-size term inside every cross-head comparison is, and it grows with
context. The RNA boundary at $D=64$ we report as measured, on one corpus at
one depth, and assert no cause (\supp{app:placements}).

\paragraph{The recipe's rate and decay, and what the added runs leave open.}
Every grid trains both arms on one untuned optimizer recipe. Retuning the
rate does not rescue $\sqrt{D}$: with each arm at its own best rate on a
$\sqrt2$ grid from $\times1$ to $\times2.8$, $\sqrt{D}$ still costs
$+0.0028$~\bpb{} at $D=128$ and $+0.0087$ at $D=64$ (25M, three seeds). The
best rate lies at the grid's end, so we have not located it. The recipe's
nominal weight decay never acted; making it act moves the penalty by less
than the bar (\supp{app:rate}). The gains result rests on one recipe and one
gain rate, with gains shared across heads. The margin-restoring scales at
new contexts are post hoc, and at long context the narrow head trails the
wide one at the optimal scale by $0.002$--$0.007$~\bpb{}, for reasons we did
not study.

\paragraph{Downstream evaluation and the causal regime.}
We report validation loss and claim nothing downstream. On CORE
\citep{li2024datacomp}, 22 zero- and few-shot tasks, a pre-registered
comparison at 201M and 393M block parameters reads the fixed scale and
$\sqrt{D}$ as tied on all three pairs: the benchmark does not resolve loss
gains of $0.0013$--$0.0068$~\bpb{} at these sizes (\supp{app:core}). Every conclusion
is established for causal models trained by next-token cross-entropy; a
pooled classification readout holds a different operating point, and we did
not test bidirectional attention.

\section{Conclusion}\label{sec:conclusion}
The constant attention divides by was chosen for a network nobody trains:
derived for independent queries and keys with unit-variance entries,
$s=\sqrt{D}$ cancels a shrinkage of cosine statistics with the head
dimension that trained networks barely exhibit. Once queries and keys are
normalized without learnable gains, the scale is the coordinate that
sets attention's dynamic range, and its loss-optimal value does not follow
the head dimension. It stays at $s^*=16$ across head dimensions, shapes,
sizes, vocabularies and two modalities, with one slight RNA exception,
to 8K tokens, and moves one step sharper by 32K at both head
dimensions alike, while $\sqrt{D}$ doubles from $D=32$ to $128$. The
reason is the query--key gap, nearly fixed across head dimensions; the
half-mass threshold explains why $\sqrt{D}$ misses but does not derive 16. Where the scale itself moves, with
context or under learned gains, the margin stays near the threshold: the
optimum is fixed more nearly in resolution than in sharpness, a regularity
we measure and do not derive. Training absorbs much of any imposed scale, so
gradient descent does not hand back the operating scale. Calibrate the scale once on a small proxy of the same
architecture, data and context and freeze it, or, for causal
next-token prediction on text and RNA with gain-free normalized queries
and keys, to 8K tokens, set $s=16$. Decoupled from the head dimension,
the scale drops out of the width-versus-depth comparisons that $\sqrt{D}$
had quietly entered, through a term that grows with context, and the
head dimension becomes a nearly free choice between 64 and 128 at
2K tokens.

\clearpage
\section*{AI use statement}
Generative AI tools were used in four ways. First, to aid and polish the
writing: the authors drafted and revised the text, and AI tools proposed
edits for clarity, concision and consistency of terminology, which the
authors accepted or rejected sentence by sentence. Second, to draft sections
of the paper from the authors' outline, results and decisions; every draft
was rewritten and checked by the authors against the committed experimental
record, and the research questions, the experimental design, the
pre-registered rules and predictions, the interpretation of the results and
the claims are the authors' own. Third, for retrieval and discovery, to
locate related work and to check citation details; every cited work was
read and verified against its source by the authors. Fourth, to assist in
proving mathematical claims: AI tools helped write and debug the Lean~4
formalizations of \supp{app:theory}, whose statements were specified by the
authors and whose proofs are checked by the Lean kernel against Mathlib. We
did not use generative AI tools for research ideation or execution, or for
generating synthetic datasets. We have reviewed all AI-assisted work and
take responsibility for the final content of this work, including text,
claims and artifacts produced with the aid of generative AI.

\section*{Reproducibility statement}
Every number in the paper and its appendix is read from a committed score
file by a deterministic scorer, and at the current commit each scorer
re-derives its file byte for byte from the per-cell records. Every
experiment at the current commit was pre-registered, its rules, predictions
and falsifiers committed before the first cell ran; the sweeps from the
earlier version of the code, marked $^\dagger$, were not. One recipe sizes every model from its parameter count
(\S\ref{sec:method}). Text trains on ClimbMix \citep{diao2025climb} with a
32K-token byte-pair tokenizer; RNA trains on Ensembl complementary DNA,
whose species, genome assemblies and splits are listed in
\supp{app:placements}. Training seeds are 0, 1 and 2 on text and 42, 43 and
44 on RNA, and each cell records its own. At the current commit every cell's
loss is read on the same 100 held-out batches, the probe on 16 batches of
four sequences, and CORE on every item of its 22 tasks (\supp{app:core});
the noise bar, and the guard rule that voids a cell that trained unstably,
are defined in \supp{app:bars}. The Lean proofs build with Lean and Mathlib
v4.30.0, and each proved result has a numerical check (\supp{app:theory}).
Every model we trained ran on one node with two NVIDIA Hopper GPUs,
except the learning-rate cells of \supp{app:rate}, seeds 1 and 2 of the
scale rung and its 864M pair (\supp{app:scale}) and the 64K-token cells
(\supp{app:context}), which ran on rented Hopper GPUs; the 25M sweep that
finds the operating scale takes about two hours there. The
code, with the probe, the numerical checks and the Lean proofs, is at
\url{https://github.com/cellopus/acuity-attention}; the per-cell records,
the scorers and the pre-registrations are available from the corresponding
author on request. The
attention layer and the resolution are given as pseudo-code in
\supp{app:code}.

\bibliography{refs}
\bibliographystyle{iclr2027_conference}

\clearpage
\appendix
\noindent The appendix collects the material behind the main text: the
machine-checked results and their Lean identifiers (\S\ref{app:theory}), the
window band (\S\ref{app:window}), the RNA corpus, its placements and the
public-model probe (\S\ref{app:placements}), the learnable scale
(\S\ref{app:learnable}), the per-seed tables of the head-dimension comparison
and the shape ladder (\S\ref{app:shapes}), the
operating scale of every well and the scale rung (\S\ref{app:scale}), the
noise bars, the guard rule and the
earlier sweeps (\S\ref{app:bars}), the CORE comparison (\S\ref{app:core}), the
resolution read as a diagnostic (\S\ref{app:diagnostic}), the margin's two
controls (\S\ref{app:margin}), long context (\S\ref{app:context}),
learnable per-channel gains and newer public models (\S\ref{app:gains}), the
recipe's learning rate, precision and decay (\S\ref{app:rate}), and the
attention layer and the resolution as pseudo-code (\S\ref{app:code}). Every
number is read from a committed score file.

\section{Theoretical results and machine-checked proofs}\label{app:theory}

Every theoretical result stated below has been machine-checked in Lean~4 using Mathlib (both locked at version \texttt{v4.30.0}), with no \texttt{sorry}. For each formalization, Lean's \texttt{\#print axioms} command reports only the standard foundational axioms: propositional extensionality (\texttt{propext}), classical choice (\texttt{Classical.choice}), and quotient soundness (\texttt{Quot.sound}). In addition, every proved result is accompanied by a numerical validation script in our published codebase.

We state the results in the paper's notation and give the corresponding Lean declaration identifiers after each entry. In the Lean identifiers, the attention scale $s$ is called \emph{acuity}. The identifiers omit their common namespace \texttt{Acuity}; the full name of the first is \texttt{Acuity.BaselineEquiv.rmsqk\_eq\_acuity\_at\_sqrtD}. The results are indexed in the order of their appearance in the main text; in the accompanying formal theory note, Theorems~\ref{thm:baseline}--\ref{thm:focus} correspond to Theorems~2--4, Propositions~\ref{prop:halfmass}--\ref{prop:shared} to Propositions~6, 7 and~9, and Conjecture~\ref{conj:gap} to Conjecture~8. Conjecture~\ref{conj:gap} is an empirical regularity rather than a formalized deduction, and no proof assumes it.

\paperresult{Theorem}{equivalence of baseline scaling at the isotropic coordinate}{thm:baseline}
Let $q, k \in \mathbb{R}^D \setminus \{0\}$ with $D > 0$, and let $\operatorname{rms}(x) = x / \sqrt{\tfrac{1}{D}\sum_{d=1}^D x_d^2}$ denote root-mean-square normalization without a gain. Then
\begin{equation}
  \frac{\operatorname{rms}(q)^{\top}\operatorname{rms}(k)}{\sqrt{D}} \;=\; \sqrt{D}\,\hat{q}^{\top}\hat{k},
\end{equation}
where $\hat{q} = q / \|q\|_2$ and $\hat{k} = k / \|k\|_2$. Consequently, gainless RMSNorm attention with the canonical $1/\sqrt{D}$ scaling is identical to unit-sphere cosine attention at the isotropic scale $s = \sqrt{D}$.
\lean{BaselineEquiv.rmsqk_eq_acuity_at_sqrtD}.

\paperresult{Theorem}{the isotropic scale under coordinate exchangeability}{thm:isotropic}
Let $P$ be any probability measure on the unit sphere $\mathbb{S}^{D-1} \subset \mathbb{R}^D$ that is coordinate-exchangeable. Then each coordinate has the same second moment,
\begin{equation}
  \mathbb{E}\big[X_d^2\big] \;=\; \frac{1}{D}, \qquad d \in \{1, \dots, D\}.
\end{equation}
If $P$ is also sign-symmetric, invariant under $X \mapsto -X$, each coordinate has mean zero, $\mathbb{E}[X_d] = 0$. The standard Gaussian vector normalized to the unit sphere satisfies both conditions, so its cosine with any coordinate axis has variance exactly $1/D$ for every $D$, and $\sqrt{D}\cos\theta$ has unit variance. Furthermore, as $D \to \infty$, the standardized cosine $\sqrt{D}\cos\theta$ converges almost surely to a standard normal random variable, and hence in distribution to $\mathcal{N}(0, 1)$ (Poincar\'e--Borel).
\lean{IsotropicNull.sq_moment_of_symmetric},
\lean{IsotropicNull.mean_zero_of_symmetric},
\lean{IsotropicNull.sphereInit_variance},
\lean{PoincareBorel.standardized_cosine_tendsto_ae}.

\paperresult{Theorem}{the scale induces a strict bijection on attention entropy}{thm:focus}
Let $c_1, \dots, c_T$ be cosine similarities, not all equal. Define the softmax distribution $p_i(s) = \exp(s c_i) / \sum_{j=1}^T \exp(s c_j)$ and the effective attention span $n_{\mathrm{eff}}(s) = \exp(H(p(s)))$, where $H(p) = -\sum_{i=1}^T p_i \ln p_i$ is the Shannon entropy. Then
\begin{equation}
  \frac{dH}{ds} \;=\; -s \operatorname{Var}_{p(s)}(c),
\end{equation}
and $n_{\mathrm{eff}}(s)$ is strictly decreasing on $[0, \infty)$. Furthermore, $n_{\mathrm{eff}}$ is a continuous bijection from $[0, \infty)$ onto $(m, T]$, where $m = \sum_{i=1}^T \mathbb{I}(c_i = \max_j c_j)$ is the multiplicity of the maximal cosine: every effective span in $(m, T]$ is realized by a unique scale $s \ge 0$.
\lean{Thermometer.hasDerivAt_entropy},
\lean{Thermometer.focus_strictAntiOn},
\lean{Thermometer.existsUnique_focus_eq}.

\paperresult{Proposition}{the half-mass threshold}{prop:halfmass}
Suppose a target key with cosine gap $\Delta > 0$ competes against $B > 0$ identical background keys. Its softmax attention mass is
\begin{equation}
  p_+(s) \;=\; \frac{1}{1 + B e^{-s\Delta}}.
\end{equation}
For any $\varepsilon \in (0, 1)$, the condition $p_+ \ge 1 - \varepsilon$ holds if and only if
\begin{equation}
  s \;\ge\; \frac{\ln B + \ln\big(\frac{1-\varepsilon}{\varepsilon}\big)}{\Delta}.
\end{equation}
At the half-mass boundary, $\varepsilon = \tfrac{1}{2}$, the condition reduces to $p_+ \ge \tfrac{1}{2} \iff s \ge \ln B/\Delta$. For the last query of a causal window of $T$ tokens, whose target competes against $B = T - 1$ other keys, the half-mass condition is equivalent to
\begin{equation}
  \rho \;\equiv\; \frac{s\Delta}{\ln(T-1)} \;\ge\; 1.
\end{equation}
\lean{Rayleigh.retrieval_iff_acuity},
\lean{Rayleigh.half_mass_threshold}.

\paperresult{Proposition}{a context-invariant minimum at fixed geometry and a context-scaling wall}{prop:context}
Let the cosine gaps between a target and its $B$ competing keys follow a Gaussian model with mean $\Delta$ and variance $\sigma^2 > 0$, and let
\begin{equation}
  \bar{R}(s) \;=\; \ln\big(1 + B e^{\varphi(s)}\big), \qquad \text{where} \quad \varphi(s) \;=\; -s\Delta + \tfrac{1}{2}s^2\sigma^2.
\end{equation}
By Jensen's inequality and the Gaussian moment-generating function, $\bar{R}$ bounds the expected cross-entropy retrieval loss from above; this step motivates the surrogate and is not formalized. Then:
\begin{enumerate}
  \item $\bar{R}(s)$ attains a unique global minimum at
  \begin{equation}
    \bar{s} \;=\; \frac{\Delta}{\sigma^2},
  \end{equation}
  which does not depend on the competitor count $B$.
  \item At $s = 0$, $\bar{R}(0) = \ln(1 + B)$, which is $\ln T$ for $B = T-1$: a retrieval wall that grows logarithmically with the context length.
  \item If the residual background mass at the minimum is bounded, $B e^{\varphi(\bar{s})} \le \eta$, the depth of the loss well satisfies
  \begin{equation}
    \bar{R}(0) - \bar{R}(\bar{s}) \;\ge\; \ln(1+B) - \ln(1 + \eta).
  \end{equation}
\end{enumerate}
\emph{Remark.} The analytical minimum $\bar{s} = \Delta/\sigma^2$ overshoots the measured optimum two- to fourfold; the proposition is used only for its structure, the decoupling of the loss minimum from the context length. That decoupling holds at fixed gap statistics $\Delta$ and $\sigma$, and training changes them with the context. From 2K to 32K tokens the trained gap at $s=16$ widens by $15$--$19\%$ while $\ln(T-1)$ grows by $36\%$, and the measured optimum moves one step sharper (\supp{app:context}).
\lean{MatchedFilter.argmin_le},
\lean{MatchedFilter.argmin_unique},
\lean{MatchedFilter.wall_at_zero},
\lean{MatchedFilter.depth_ge_resolved}.

\paperresult{Proposition}{a shared scale as a curvature-weighted compromise}{prop:shared}
Let units $u \in \mathcal{U}$ (layers or heads) have quadratic loss profiles $L_u(s) = \tfrac{1}{2}w_u(s - c_u)^2$ with curvatures $w_u \ge 0$ and total curvature $W = \sum_{u} w_u > 0$, and let a single shared scale pay $L(s) = \tfrac{1}{2}\sum_u w_u(s - c_u)^2$. Then:
\begin{enumerate}
  \item The loss decomposes as
  \begin{equation}
    L(s) \;=\; L(\hat{s}) + \tfrac{1}{2}W(s - \hat{s})^2, \qquad \text{where} \quad \hat{s} \;=\; \frac{1}{W}\sum_{u\in\mathcal{U}} w_u c_u.
  \end{equation}
  \item The gain from full per-unit freedom, setting $s_u = c_u$ for every unit, is exactly
  \begin{equation}
    L(\hat{s}) \;=\; \tfrac{1}{2}W\operatorname{Var}_w(c),
  \end{equation}
  where $\operatorname{Var}_w(c) = \sum_u \frac{w_u}{W}(c_u - \hat{s})^2$ is the curvature-weighted variance of the individual optima.
  \item If per-unit scales deviate from their optima by $\eta_u = s_u - c_u$, the excess loss is exactly $\tfrac{1}{2}\sum_u w_u \eta_u^2$.
\end{enumerate}
\lean{Compromise.loss_decomposition},
\lean{Compromise.wmean_isMin},
\lean{Compromise.freedom_gain},
\lean{Compromise.overdrive_penalty}.

\paperresult{Conjecture}{training pins the query--key gap}{conj:gap}
On text, at the loss optimum, the trained query--key angular margin $\dqk$ is nearly independent of the head dimension. In an earlier probe,
\begin{equation}
  \dqk(D=32) \approx 0.522, \quad \dqk(D=64) \approx 0.502, \quad \dqk(D=128) \approx 0.486,
\end{equation}
a variation under $7\%$ across a fourfold range of head dimensions, where the isotropic prior predicts a factor of two. Under the current text recipe, the gap is $0.51$ at $D=64$ against $0.49$ at $D=128$, where the isotropic prior predicts the narrow head's gap $\sqrt{2}$, or $41\%$, wider. The mechanism that pins the gap during training is open.

\section{The window band}\label{app:window}

\paragraph{Design.}
The context scan comes from the earlier version of the code$^\dagger$: one
training seed of a depth-8 model of width 768 with 64-dimensional heads,
trained at contexts of 512, 1K and 2K tokens for 3,744 steps each, at
$s=8$, 12, 16 and 22, and read on ten paired evaluation windows per cell.
The cell at $s=8$ and 2K tokens is the isotropic baseline of the
head-dimension comparison in the same code. A probe of each cell at its
own context gives $\dqk$ and $\rhoinv$, and a pre-registered test scored
the scan. Table~\ref{tab:window} gives every cell.

\begin{table}[ht]\centering
  \caption{The context scan: held-out loss (\bpb, ten paired evaluation windows) and $\rhoinv$ at each context and scale, one training seed. $^*$~The isotropic baseline of the head-dimension comparison in the same code; not probed.}
  \label{tab:window}
  \small\setlength{\tabcolsep}{5pt}
  \begin{tabular}{llcccc}\toprule
    $T$ & & $s=8$ & $s=12$ & $s=16$ & $s=22$ \\\midrule
    512 & loss & 0.9618 & 0.9588 & 0.9582 & 0.9590 \\
        & $\rhoinv$ & 0.81 & 1.02 & 1.16 & 1.27 \\
    1K & loss & 0.9297 & 0.9245 & 0.9241 & 0.9249 \\
         & $\rhoinv$ & 0.75 & 0.95 & 1.11 & 1.25 \\
    2K & loss & 0.9206$^*$ & 0.9134 & 0.9121 & 0.9128 \\
         & $\rhoinv$ & -- & 0.90 & 1.07 & 1.23 \\
    \bottomrule
  \end{tabular}
\end{table}

\paragraph{The optimum stays and the threshold moves.}
At every context the loss is lowest at 16. The penalty of the isotropic
scale grows with the context, $0.0036$, $0.0057$ and $0.0086$~\bpb{} at 512,
1K and 2K tokens, while the well around 16 flattens as the context
shortens: at 512 tokens the scales 12 to 22 lie within $0.0008$ of one
another, and at 2K the blurry neighbour 12 costs $0.0013$ against $0.0007$
for the sharp neighbour 22. The resolution at 16 drifts upward as the
context shortens, $1.07$, $1.11$ and $1.16$ at 2K, 1K and 512 tokens,
inside the band at every context.

\paragraph{How the gap moves with the context.}
The trained gap at 16 falls from $0.508$ at 2K tokens to $0.481$ at 1K
and $0.453$ at 512, $11\%$ over the fourfold range, where holding
$\rhoinv$ fixed would take $18\%$. The pre-registered test predicted a fall
deep enough to hold $\rhoinv$ in place; it failed on its committed bands,
though the gap did not stay flat in the context, which would have refuted it
outright. A window
control splits the fall in two. The model trained at 2K tokens, probed
on windows of 512, reads a gap of $0.405$, $20\%$ below its value at its own
context: with fewer keys the top cosine is lower. The model trained at 512
tokens reads $0.453$ on the same windows, $12\%$ above that: training at the
shorter context widens the gap, against the mechanical term. The net fall
is the mechanical one, partly offset by training, so the resolution rises
as the context shortens rather than being held at the threshold.

\section{RNA placements and the public-model probe}\label{app:placements}
\paragraph{The corpus.}
The RNA corpus is the complementary-DNA sequence of the annotated
transcripts of 16 animal and 16 plant species in Ensembl
\citep{yates2016ensembl,yates2026ensembl}, downloaded in June 2026; the FASTA headers record
each species' genome assembly (Table~\ref{tab:species}) but not the Ensembl
release. Transcripts pass filters on length and on the fraction of unknown
bases. Four species, goat, medaka, mustard and potato, are held out whole
for a separate evaluation; of the other 28, 2\% of transcripts, chosen by a
hash of the transcript identifier, form the validation split on which every
RNA loss in the paper is read.

\begin{table}[ht]\centering
  \caption{The 32 species of the RNA corpus and their genome assemblies, as recorded in the Ensembl FASTA headers. $^*$~Held out whole from training and validation.}
  \label{tab:species}
  \small\setlength{\tabcolsep}{5pt}
  \begin{tabular}{llll}\toprule
    animal & assembly & plant & assembly \\\midrule
    cat & F.catus\_Fca126\_mat1.0 & Arabidopsis & TAIR10 \\
    cattle & ARS-UCD2.0 & barley & MorexV3\_pseudomolecules\_assembly \\
    chicken & bGalGal1.mat.broiler.GRCg7b & cabbage & BOL \\
    chimpanzee & Pan\_tro\_3.0 & durum wheat & Svevo.v1 \\
    dog & ROS\_Cfam\_1.0 & goatgrass & Aet\_v4.0 \\
    frog & UCB\_Xtro\_10.0 & grape & PN40024.v4 \\
    goat$^*$ & ARS1 & maize & Zm-B73-REFERENCE-NAM-5.0 \\
    horse & EquCab3.0 & Medicago & MedtrA17\_4.0 \\
    human & GRCh38 & mustard$^*$ & Brapa\_1.0 \\
    macaque & Mmul\_10 & potato$^*$ & SolTub\_3.0 \\
    medaka$^*$ & ASM223467v1 & rapeseed & AST\_PRJEB5043\_v1 \\
    mouse & GRCm39 & rice & IRGSP-1.0 \\
    pig & Sscrofa11.1 & sorghum & Sorghum\_bicolor\_NCBIv3 \\
    rat & GRCr8 & soybean & Glycine\_max\_v2.1 \\
    sheep & ARS-UI\_Ramb\_v3.0 & tomato & SL3.0 \\
    zebrafish & GRCz11 & wheat & IWGSC \\
    \bottomrule
  \end{tabular}
\end{table}

\paragraph{The vocabulary ladder.}
The corpus (6.9G bases in the training split), read as single nucleotides, 3-mers or 5-mers in fixed,
non-overlapping frames, trains a causal model of 12 layers of width 768
(85M block parameters) at a context of 2K tokens for 1,920 steps of
512K tokens at every rung. The rungs are matched in tokens, so every
query weighs the same number of keys and the model takes the same number
of updates, and they see 1.0G, 3.0G and 5.0G bases. The grid is the
$\sqrt2$ grid from $5.66$ to 32 at $D=64$ and $D=128$, on seeds 42, 43 and
44; the 5-mer rung adds the quarter step $13.45$ at both head dimensions
and $19.03$ at $D=64$.
The single-nucleotide rung trains its embedding and output layers at a
quarter of the recipe's rate: a six-row table receives a full gradient on
every row at every step, and at the recipe's rate its updates spiked at
depth 12 and its well in the scale was suppressed.
The 3- and 5-mer rungs use the recipe's rate, so the ladder changes the
rate of those two layers along with the vocabulary at its bottom rung.
Table~\ref{tab:ladder} gives every placement.

\begin{table}[ht]\centering
  \caption{The RNA vocabulary ladder, per seed (42, 43, 44): the operating scale $s^*$ on the $\sqrt2$ grid (the 5-mer rung at $D=64$ on the quarter-step grid; on that grid the $D=128$ 5-mer optimum reads 16, 13.45 and 13.45, within a bar of 16), $\rhoinv^*$ at it, and the three-seed means of the trained gap at $s=16$ and of the loss paid at the isotropic scale (bits per base, loss at $\sqrt{D}$ minus loss at 16).}
  \label{tab:ladder}
  \small\setlength{\tabcolsep}{4pt}
  \begin{tabular}{lccccc}\toprule
    tokens & $D$ & $s^*$ & $\rhoinv^*$ & $\dqk(16)$ & penalty at $\sqrt{D}$ \\\midrule
    6 (1-mer) & 128 & 22.6, 16, 16 & 1.29, 1.05, 1.02 & 0.492 & $+0.0087$ \\
    89 (3-mer) & 128 & 16, 16, 16 & 0.98, 0.98, 0.99 & 0.469 & $+0.0023$ \\
    1,371 (5-mer) & 128 & 16, 16, 16 & 0.99, 0.99, 0.99 & 0.471 & $+0.0018$ \\
    6 (1-mer) & 64 & 16, 11.3, 16 & 1.13, 0.87, 1.13 & 0.540 & $+0.0374$ \\
    89 (3-mer) & 64 & 11.3, 11.3, 11.3 & 0.84, 0.84, 0.83 & 0.503 & $+0.0090$ \\
    1,371 (5-mer) & 64 & 13.45, 13.45, 13.45 & 0.93, 0.92, 0.93 & 0.489 & $+0.0040$ \\
    \bottomrule
  \end{tabular}
\end{table}

\paragraph{Where the isotropic scale reverses a comparison.}
Over single nucleotides the 64-dimensional head is better at its optimum
than the 128-dimensional one by $0.0153$, $0.0129$ and $0.0102$ bits per
base on the three seeds (mean $0.0128$, nine times the three-seed bar),
the one outright narrow-head win we have. The isotropic scale reverses
that order on every seed. With each head at its own $\sqrt{D}$, the
narrow head reads $0.037$, $0.002$ and $0.012$ bits per base worse (mean
$0.017$); with both at 16 it reads $0.020$, $0.005$ and $0.010$ better
(mean $0.012$). Over 3-mers and 5-mers the isotropic scale makes the
narrow head look worse by $0.008$ and $0.004$, and at the operating scale
the two tie (over 5-mers within $0.0001$ bits per base at their own
optima, though at the fixed 16 the narrow head trails by $0.0017$, about one
bar). The width-against-depth ladder of \S\ref{sec:practice}
shows the isotropic scale inflating a comparison; here it inverts one.
Over single nucleotides the narrow head also holds a flatter per-layer
profile, a coefficient of variation of $\rhoinv(16)$ across layers of
$0.10$--$0.13$ against $0.19$--$0.22$ for the wide head; we record that as
a correlate of the win, not its mechanism, and build nothing on the win.

\paragraph{The quarter step at the narrow head.}
On the $\sqrt2$ grid the 5-mer optimum at $D=64$ fell at $11.31$ on two
seeds and at 16 on the third, so a pre-registered extension added the quarter
steps $13.45$ and $19.03$ at $D=64$, and $13.45$ at $D=128$ as a control,
on all three seeds. At $D=64$ the three-seed means read $1.7744$, $1.7730$,
$1.7747$, $1.7752$ and $1.7769$ bits per base at $s=11.31$, $13.45$, 16,
$19.03$ and $22.63$: one well, lowest at the quarter step $13.45$ on every
seed, $0.0018$ below 16 on the mean ($0.0026$, $0.0013$ and $0.0014$ per
seed, against a three-seed bar of $0.0014$), with $\rhoinv^*=0.93$, inside
the band. Its sharp side is shallow: $19.03$ sits $0.0005$ above 16. The
$D=128$ control dips too: $13.45$ reads $0.0005$ below 16 on the mean,
under a bar, with $\rhoinv=0.90$ there, and it is the optimum on two of the
three seeds. At quarter-step resolution the narrow head's optimum is
$13.45$ and the wide head's lies between $13.45$ and 16. We state every
$s^*$ at the resolution of the grid it was read on.

\paragraph{The public-model probe.}
Public checkpoints carry their scale in learned normalization gains and
were trained by others, so the probe of \S\ref{sec:invariant} is adapted
in four ways, all fixed before any model was read. First, the scale is
measured rather than set: a hook on each attention layer receives the
post-rotary queries and keys, and a head's effective scale
$s_{\mathrm{eff}}$ is the median, over the eight keys with the largest
attention weight for each included query, of $\|q\|\,\|k\|/\sqrt{D}$, the
factor that multiplies the cosine in the model's actual logit. Second, the
gap is taken against the attended key: $\dqk$ is the mean, over included
queries, of the cosine of the key with the largest attention weight minus
the median cosine of the other allowed keys. Third, two exclusions control
for attention sinks \citep{xiao2024streamingllm}: the first four positions
are not used as keys, queries before position 64 are not read, and a query
needs at least eight allowed competitors. Fourth, the summary is taken at
mid-depth: $\rhoinv_h=s_{\mathrm{eff},h}\,\Delta_{QK,h}/\ln(T-1)$ per
head, the median over heads in each layer, and the mean over layers 2 to
$L-4$, with the coefficient of variation across those layers as the depth
profile. Every model reads the same neutral text, a held-out ClimbMix
shard tokenized by the model's own tokenizer and packed into full blocks
of $T$ tokens, 4K for OLMo-2, its native context, and 8K for Qwen3,
whose native window is 32K; 128K tokens per model (64K for the
largest OLMo-2). Table~\ref{tab:public} gives the readings.

\begin{table}[ht]\centering
  \caption{The eight public query--key-normalized models, read by the adapted probe at mid-depth: the probed context $T$, the effective scale, the trained gap and the resolution, and the coefficient of variation of $\rhoinv$ across mid-depth layers.}
  \label{tab:public}
  \small\setlength{\tabcolsep}{5pt}
  \begin{tabular}{lcccccc}\toprule
    model & $T$ & $s_{\mathrm{eff}}$ & $\dqk$ & $\rhoinv$ & depth CV \\\midrule
    OLMo-2 1B & 4K & 16.9 & 0.546 & 1.13 & 0.08 \\
    OLMo-2 7B & 4K & 12.0 & 0.670 & 1.01 & 0.08 \\
    OLMo-2 13B & 4K & 11.5 & 0.748 & 1.08 & 0.11 \\
    OLMo-2 32B & 4K & 11.2 & 0.639 & 0.89 & 0.33 \\
    Qwen3 0.6B & 8K & 73.1 & 0.197 & 1.25 & 0.12 \\
    Qwen3 1.7B & 8K & 67.1 & 0.203 & 1.25 & 0.11 \\
    Qwen3 4B & 8K & 37.3 & 0.318 & 1.28 & 0.15 \\
    Qwen3 8B & 8K & 36.8 & 0.327 & 1.29 & 0.14 \\
    \bottomrule
  \end{tabular}
\end{table}

\begin{revblock}Four newer releases, read by the generalized probe, are in
\supp{app:gains} (Table~\ref{tab:n3}).\end{revblock}

\paragraph{What the public readings were registered against.}
Two pre-registered tests scored these readings against a wider band,
$\rhoinv\in[0.6,1.6]$: the four OLMo-2 sizes landed in it, and the four
Qwen3 sizes landed in it with a within-layer spread of $s_{\mathrm{eff}}$
across heads, a coefficient of variation of $0.16$--$0.23$, under the
committed $0.5$. The main text reads the same numbers against its own
band, $[0.90,1.25]$, after the fact. The same study probed nine models
without query--key normalization, from the Pythia and OLMo-1 families, and
its pre-registered majorities for them failed: 6 of 9 in band and 5 of 9
flat in depth. On a reading made after the fact, the misses concentrate in
layers whose heads select keys by their norm rather than their direction,
which a cosine gap does not measure. Those models are outside this paper's
scope, attention with normalized queries and keys, and we do not use them.
Qwen3 was probed below its native window. At 32K tokens the unit
$\ln(T-1)$ is $15\%$ larger, so its native-window resolution would read
$1.08$--$1.12$ if its gap did not grow with the context and $1.24$--$1.29$
if the gap grew in full; \S\ref{sec:invariant} finds the gap grows part of
the way.

\section{The learnable scale}\label{app:learnable}
\paragraph{Design.}
Two pre-registered experiments trained thirteen models with a learnable global
scale, all on the $D=128$ reference cell of \S\ref{sec:constant} (8 layers
of width 512, 25M block parameters, seed 0, 1,920 steps), and compared each
with the same cell at fixed $s=16$, which reads $0.95482$~\bpb{}. They
cover three routes. On the recipe's own route the scale is one more
parameter of the trunk's optimizer, on the trunk's schedule. As shipped,
the recipe holds that parameter in bf16, where its updates fall below the
format's resolution, so the three control runs from 8, 16 and 32 never
move; this is a precision no-op, not a finding, and two controls with the
parameter in fp32, both from 8, repair it. On the decoupled route the scale
is $s=e^{\theta}$ on its own optimizer, its rate held for the first fifth of
training, decayed to zero over the next fifth and then frozen, at rates
$0.01$ and $0.03$ from 8, 16 and 32. The tracking route is the same with
the rate held for four fifths and decayed over the last fifth, from 8 and
32. Table~\ref{tab:learnable} gives every run.

\begin{table}[ht]\centering
  \caption{The thirteen learnable-scale runs on the $D=128$ reference cell (seed 0, 1,920 steps): the route, its rate (for the recipe's route, the multiple of the trunk's rate), the starting point, the scale at 20\% and 40\% of training and at the end, the loss against the same cell at fixed $s=16$ (\bpb), and $\rhoinv$ at the end.}
  \label{tab:learnable}
  \small\setlength{\tabcolsep}{4pt}
  \begin{tabular}{llcccccc}\toprule
    route & rate & start & $s$ at 20\% & $s$ at 40\% & final $s$ & loss $-$ fixed 16 & $\rhoinv$ \\\midrule
    recipe, bf16 & $\times1$ & 8 & 8.00 & 8.00 & 8.00 & $+0.0102$ & 0.70 \\
     & $\times1$ & 16 & 16.00 & 16.00 & 16.00 & $+0.0002$ & 1.03 \\
     & $\times1$ & 32 & 32.00 & 32.00 & 32.00 & $+0.0036$ & 1.40 \\
    \midrule
    recipe, fp32 & $\times1$ & 8 & 9.33 & 10.09 & 10.89 & $+0.0036$ & 0.83 \\
     & $\times16$ & 8 & 18.46 & 20.16 & 21.49 & $-0.0008$ & 1.21 \\
    \midrule
    decoupled & 0.01 & 8 & 21.27 & 22.36 & 22.36 & $-0.0009$ & 1.23 \\
     & 0.01 & 16 & 21.46 & 22.34 & 22.34 & $+0.0016$ & 1.20 \\
     & 0.01 & 32 & 21.16 & 21.88 & 21.88 & $+0.0031$ & 1.18 \\
     & 0.03 & 8 & 21.74 & 22.75 & 22.75 & $+0.0006$ & 1.22 \\
     & 0.03 & 16 & 21.27 & 22.39 & 22.39 & $+0.0029$ & 1.20 \\
     & 0.03 & 32 & 20.97 & 22.01 & 22.01 & $+0.0028$ & 1.18 \\
    \midrule
    tracking & 0.01 & 8 & 21.30 & 22.63 & 23.90 & $-0.0008$ & 1.27 \\
     & 0.01 & 32 & 21.24 & 22.26 & 23.36 & $+0.0029$ & 1.23 \\
    \bottomrule
  \end{tabular}
\end{table}

\paragraph{Every route that moves lands one step sharp.}
On the recipe's route in fp32 the learned value follows the scale's own
learning rate: from 8 it reaches $10.9$ at the trunk's rate and $21.5$ at
sixteen times that rate, so choosing the rate is the sweep in another
coordinate. The decoupled runs become independent of where they start:
from all three starting points and at both rates they freeze at
$21.9$--$22.8$, within $4\%$ of one another, one grid step sharp of the
operating scale. The tracking runs, which keep moving, drift further, to
$23.4$ and $23.9$, at about $10^{-4}$ per step in $\ln s$ while their rate
is held, and never turn back toward 16. The nine runs that reach this
basin, the six decoupled runs, the two tracking runs and the fp32 control
at the larger rate, sit $+0.0013$~\bpb{} above fixed 16 on average, from
$-0.0009$ to $+0.0031$, against $+0.0016$ for a fixed model at $22.63$ on
the same seed, with $\rhoinv$ of $1.18$--$1.27$: they sit on the fixed
family's well, one grid step sharp of its minimum. No learnable run beats
fixed 16 by more than a fraction of a bar.

\begin{revblock}
\paragraph{Three seeds and two head dimensions.}
A later pre-registered extension trained the decoupled route at rate
$0.01$ from 8, 16 and 32 on two more seeds at $D=128$ and on three at
$D=64$, each against the same seed's fixed-16 cell
(Table~\ref{tab:learnable3}). On every seed at both head dimensions the
three runs end within $2.5\%$ of one another. At $D=128$ they settle at
$21.5$--$22.5$ and at $D=64$ at $19.9$--$20.3$, so the learned scale moves
$10\%$ between the head dimensions, where $\sqrt{D}$ moves $41\%$. Over
nine runs at each head dimension the loss is $+0.0002$ and $+0.0008$~\bpb{}
above fixed 16, under the nine-run bar of $0.0008$ (at $D=64$ by
$0.00002$), so the learned scalar ties fixed 16 at both. The runs from 32
pay the most at $D=64$, $+0.0015$ to $+0.0019$ on every seed.

\begin{table}[ht]\centering
  \caption{The decoupled learnable scale (rate $0.01$, from 8, 16 and 32)
  on three seeds at each head dimension: the final scale, the largest ratio
  between one seed's three finals, the loss against the same seed's fixed
  16 (\bpb) and $\rhoinv$ at the end. Seed 0 at $D=128$ is
  Table~\ref{tab:learnable}'s three rows at rate $0.01$.}
  \label{tab:learnable3}
  \small\setlength{\tabcolsep}{4pt}
  \begin{tabular}{lccccc}\toprule
    $D$ & runs & final $s$ (geometric mean) & spread per seed & loss $-$ fixed 16, mean (range) & $\rhoinv$ \\\midrule
    128 & 9 & 21.5--22.5 (22.1) & $\le 2.5\%$ & $+0.0002$ ($-0.0014$ to $+0.0031$) & 1.16--1.23 \\
    64 & 9 & 19.9--20.3 (20.1) & $\le 1.1\%$ & $+0.0008$ ($-0.0009$ to $+0.0019$) & 1.19--1.23 \\
    \bottomrule
  \end{tabular}
\end{table}
\end{revblock}

\paragraph{The path dependence the decoupled route removes.}
In an earlier version of the code$^\dagger$, a learnable global scale on
the recipe's route at sixteen times the trunk's rate climbed from 8 to
about 14 and tied fixed 16, while runs started at 16 and 24 stayed where
they began. The decoupled route was designed to remove that dependence on
the starting point, and it does; what it finds instead is the basin one
step sharp.

\paragraph{Per-layer and per-head scales.}
The evidence for the reading of Proposition~\ref{prop:shared} in
\S\ref{sec:invariant} comes from the earlier version of the code$^\dagger$.
On a depth-8 text model with 64-dimensional heads trained at 16, moving one
layer's scale at evaluation while the other seven stay at 16, with ten
paired evaluation seeds per cell, finds every layer's loss lowest at 16: one
layer at 12 costs $0.0039$--$0.0083$~\bpb{} and at 20 costs
$0.0016$--$0.0033$, depending on the layer, and at 8 costs
$0.020$--$0.044$, curvatures that differ by up to $2.3\times$ between
layers around a shared optimum. This reads the trained geometry's own
preference, which re-centres on its training scale (\S\ref{sec:invariant});
what it shows is that no layer wants to leave the shared scale, which is
the gain per-layer freedom would need. Trained with that freedom, on a 12-layer family with
64-dimensional heads and three seeds$^\dagger$, learned per-layer scales
land $0.00003$~\bpb{} and learned per-head scales $0.00031$ from one fixed
scale: neutral. An earlier version of this comparison, over depths 4 to 12
on one seed, initialized the learnable scale incorrectly; its numbers are
withdrawn.

\section{Per-seed tables: the head-dimension comparison and the shape ladder}\label{app:shapes}
\paragraph{The head-dimension comparison.}
Table~\ref{tab:headdim} gives the text head-to-head of
Section~\ref{sec:cost} seed by seed: the reference model, 8 layers of width
512 at 25M block parameters, at $D=64$ (8 heads) and $D=128$ (4 heads) on
the full grid and three paired seeds. Every seed places the $D=64$ optimum
at 16; seed 1 places the $D=128$ optimum one step sharper. The narrow head
beats the untuned wide baseline on every seed, trails it by at most
$0.0005$ at $s=16$, and pays $2.8$ to $7.5$ times its isotropic penalty
seed by seed, $4.6$ on the means.

\begin{table}[t]\centering
  \caption{The head-dimension comparison on text, three seeds, seed-matched (\bpb). ``Freed'' is the untuned $D=128$ baseline minus the tuned $D=64$ model; the head-count margin is $D=128$ minus $D=64$, both at $s=16$, and the tuned margin $D=128$ minus $D=64$, each at its own optimum, so both are negative when the narrow head is worse.}
  \label{tab:headdim}
  \small\setlength{\tabcolsep}{4pt}
  \begin{tabular}{lccccc}\toprule
    seed & $s^*_{64}$ / $s^*_{128}$ & freed & head-count margin & tuned margin & penalty at $\siso$, 64 / 128 \\\midrule
    0 & 16 / 16 & $+0.0014$ & $-0.0005$ & $-0.0005$ & 0.0106 / 0.0018 \\
    1 & 16 / 22.6 & $+0.0034$ & $+0.0002$ & $-0.0002$ & 0.0087 / 0.0031 \\
    2 & 16 / 16 & $+0.0014$ & $+0.0002$ & $+0.0002$ & 0.0090 / 0.0012 \\
    mean & 16 on 3/3 / 2/3 & $+0.0020$ & $0.0000$ & $-0.0002$ & 0.0094 / 0.0021 \\
    \bottomrule
  \end{tabular}
\end{table}

\paragraph{The shape ladder.}
Three shapes share a budget of about 50M block parameters: (width, depth)
$(512,16)$, $(640,10)$ and $(768,7)$, with $50.3$M, $49.2$M and $49.5$M
block parameters. Each is trained at $D=128$ and at $D=64$, so with 4, 5
and 6 or 8, 10 and 12 heads, on the full $\sqrt2$ grid from $5.66$ to
$45.25$ and on seeds 0, 1 and 2: 126 cells of 1,536 steps of 512K
tokens, 805M tokens each. The recipe's reference model is held at an
aspect ratio of 64 for all three shapes, so the batch and learning rate
follow the parameter count and not the shape, while the horizon is a fixed
1,536 steps.
Table~\ref{tab:shapes} gives the three-seed means and
Table~\ref{tab:shapes-seed} every seed.

\begin{table}[t]\centering
  \caption{Width against depth at 50M block parameters: the six arms on three seeds at the operating and the isotropic scale (\bpb, three-seed means). ``At $s^*$'' is each seed's own optimum, and the penalty is the loss at $\sqrt{D}$ minus the loss at 16, so for the middle shape at $D=128$, whose optimum is $22.6$ on two seeds, it is not the difference of the two loss columns. The cross reading is wide/128 minus deep/64.}
  \label{tab:shapes}
  \begin{tabular}{llcccc}\toprule
    shape (width, depth) & $D$ (heads) & $s^*$ on seeds 0/1/2 & at $s^*$ & at $\siso$ & penalty \\\midrule
    deep (512, 16) & 128 (4) & 16 / 16 / 16 & 0.90577 & 0.90893 & $+0.0032$ \\
    mid (640, 10) & 128 (5) & 22.6 / 16 / 22.6 & 0.90452 & 0.90715 & $+0.0025$ \\
    wide (768, 7) & 128 (6) & 16 / 16 / 16 & 0.90342 & 0.90641 & $+0.0030$ \\
    deep (512, 16) & 64 (8) & 16 / 16 / 16 & 0.90820 & 0.91713 & $+0.0089$ \\
    mid (640, 10) & 64 (10) & 16 / 16 / 16 & 0.90586 & 0.91457 & $+0.0087$ \\
    wide (768, 7) & 64 (12) & 16 / 16 / 16 & 0.90518 & 0.91357 & $+0.0084$ \\\midrule
    cross: wide/128 $-$ deep/64 & & & $-0.0048$ & $-0.0107$ & $2.2\times$ \\
    \bottomrule
  \end{tabular}
\end{table}

\paragraph{A seed moves an arm's whole well, by an amount that depends on the arm.}
Across seeds an arm's optimum loss ranges from $0.0006$ to $0.0030$~\bpb{}:
most for the deep shape at both head dimensions ($0.0027$ at $D=128$ and
$0.0030$ at $D=64$), least for the wide shape at $D=128$ and the middle
shape at $D=64$ ($0.0006$ each). Because the offset belongs to the arm and
not to the seed, the spread between shapes on a single seed changes from
seed to seed: $0.0010$, $0.0037$ and $0.0029$ at $D=128$, and $0.0023$,
$0.0049$ and $0.0027$ at $D=64$. The first seed alone read the shapes as
tied at both head dimensions; the pre-registered tie failed on the second
and third seeds. On the three-seed means the shapes span $0.0023$ at
$D=128$, within two bars, and $0.0030$ at $D=64$, where the deep shape is
last on every seed. We make no pairwise shape claim finer than about
$0.003$.

\paragraph{Placement, penalty and the cross reading on every seed.}
The optimum is 16 on 16 of the 18 wells; the middle shape at $D=128$ sits
at $22.63$ on seeds 0 and 2, where it reads $\rhoinv^*=1.21$. On the
sixteen wells at 16, $\rhoinv^*$ is $1.00$--$1.08$. On single seeds the
isotropic penalty is $0.0021$--$0.0038$ at $D=128$ and $0.0077$--$0.0098$
at $D=64$; its three-seed mean varies by at most $0.0007$ across shapes at
either head dimension. The isotropic scale exaggerates the cross reading,
wide/128 against deep/64, on every seed: the wide model leads by $0.0106$,
$0.0111$ and $0.0104$ at $\sqrt{D}$ against $0.0029$, $0.0065$ and
$0.0049$ at the operating scale, $3.7$, $1.7$ and $2.1$ times, and $2.2$
times on the means.

\begin{table}[ht]\centering
  \caption{The shape ladder on every seed (\bpb): the operating scale $s^*$ and $\rhoinv^*$ at it, the loss at $s^*$ and at $\sqrt{D}$, and the penalty, the loss at $\sqrt{D}$ minus the loss at 16.}
  \label{tab:shapes-seed}
  \small\setlength{\tabcolsep}{4pt}
  \begin{tabular}{llcccccc}\toprule
    shape (width, depth) & $D$ (heads) & seed & $s^*$ & $\rhoinv^*$ & at $s^*$ & at $\sqrt{D}$ & penalty \\\midrule
    deep (512, 16) & 128 (4) & 0 & 16 & 1.03 & 0.90420 & 0.90798 & $+0.0038$ \\
     &  & 1 & 16 & 1.00 & 0.90687 & 0.90994 & $+0.0031$ \\
     &  & 2 & 16 & 1.02 & 0.90624 & 0.90888 & $+0.0026$ \\
    mid (640, 10) & 128 (5) & 0 & 22.6 & 1.21 & 0.90479 & 0.90718 & $+0.0022$ \\
     &  & 1 & 16 & 1.02 & 0.90341 & 0.90644 & $+0.0030$ \\
     &  & 2 & 22.6 & 1.21 & 0.90536 & 0.90783 & $+0.0024$ \\
    wide (768, 7) & 128 (6) & 0 & 16 & 1.02 & 0.90377 & 0.90586 & $+0.0021$ \\
     &  & 1 & 16 & 1.02 & 0.90317 & 0.90648 & $+0.0033$ \\
     &  & 2 & 16 & 1.02 & 0.90333 & 0.90688 & $+0.0035$ \\
    \midrule
    deep (512, 16) & 64 (8) & 0 & 16 & 1.07 & 0.90666 & 0.91647 & $+0.0098$ \\
     &  & 1 & 16 & 1.06 & 0.90968 & 0.91762 & $+0.0079$ \\
     &  & 2 & 16 & 1.05 & 0.90826 & 0.91729 & $+0.0090$ \\
    mid (640, 10) & 64 (10) & 0 & 16 & 1.07 & 0.90617 & 0.91506 & $+0.0089$ \\
     &  & 1 & 16 & 1.07 & 0.90584 & 0.91470 & $+0.0089$ \\
     &  & 2 & 16 & 1.07 & 0.90557 & 0.91393 & $+0.0084$ \\
    wide (768, 7) & 64 (12) & 0 & 16 & 1.07 & 0.90439 & 0.91246 & $+0.0081$ \\
     &  & 1 & 16 & 1.08 & 0.90474 & 0.91415 & $+0.0094$ \\
     &  & 2 & 16 & 1.07 & 0.90640 & 0.91409 & $+0.0077$ \\
    \bottomrule
  \end{tabular}
\end{table}

\paragraph{The narrow head at 50M.}
At the operating scale the narrow head trails the wide one in every shape:
by $0.0024$, $0.0013$ and $0.0018$~\bpb{} on the three-seed means for the
deep, middle and wide shapes, each within two three-seed bars, and on all
nine pairs of shape and seed. The trail is about the same at every depth,
so an earlier single-seed reading that it grows with depth is withdrawn. It
is larger than the parity the main text reports at 25M, $0.0000$ on three
seeds, and at 85M and 201M, $+0.0009$ on one seed each (\S\ref{sec:cost}).

\section{The operating scale across all wells, and the scale rung}\label{app:scale}
\paragraph{Every well.}
Table~\ref{tab:constant} collects every well behind Section~\ref{sec:constant}
of the main text: the operating scale $s^*$ against the isotropic scale
$\sqrt{D}$, and the loss the isotropic scale pays against the fixed 16, at
every head dimension, size, shape, context and vocabulary we trained. On
text the optimum is 16 in every row to 8K tokens, and one step sharper at 32K; on RNA it is 16 at $D=128$ and up to
one step blurrier at $D=64$, the exception the main text discloses. The
penalty is positive in every row.

\begin{table}[t]\centering
  \caption{The operating scale across all wells: $s^*$ against the isotropic scale, and the loss paid at the isotropic scale (\bpb{} unless marked; each row is read from its experiment's committed score file). $^\dagger$~Earlier version of the training code, one training seed, not pre-registered (\S\ref{sec:method}). Seeds $a$ / $b$: $s^*$ on $a$ seeds, the penalty on $b$ (Table~\ref{tab:scale3}). $^\ddagger$~Vocabularies of 6, 89 and 1,371 tokens; bits per base; per seed in Table~\ref{tab:ladder}.}
  \label{tab:constant}
  \small\setlength{\tabcolsep}{4pt}
  \begin{tabular}{lcccccc}\toprule
    setting & blocks & $D$ & $\sqrt{D}$ & $s^*$ & penalty at $\siso$ & seeds \\\midrule
    text, $8\times512$ & 25M & 128 & 11.3 & 16 & $+0.0021$ & 3 \\
    text, $8\times512$ & 25M & 64 & 8 & 16 & $+0.0094$ & 3 \\
    text, three shapes & 50M & 128 / 64 & 11.3 / 8 & 16 (16 of 18) & $+0.003$ / $+0.009$ & 3 \\
    text, $12\times768$ & 85M & 128 & 11.3 & 16 & $+0.0018$ & 1 / 3 \\
    text, $16\times1024$ & 201M & 128 & 11.3 & 16 & $+0.0014$ & 1 / 3 \\
    text, $20\times1280$ & 393M & 128 & 11.3 & 16 & $+0.0016$ & 1 / 3 \\
    text, $26\times1664$ & 864M & 64 & 8 & -- & $+0.0052$ & 1 \\
    text, finer grid$^\dagger$ & 25--101M & 32--256 & 5.66--16 & 16--22 & -- & 1 \\
    text, $T=512$, 1k, 2k$^\dagger$ & 57M & 64 & 8 & 16 & $+0.0036$, $.0057$, $.0086$ & 1 \\
    text, $8\times512$, $T=8\mathrm{K}$ & 25M & 128 / 64 & 11.3 / 8 & 16 / 16 & $+0.0049$ / $+0.0197$ & 3 \\
    text, single documents, $T=8\mathrm{K}$ & 25M & 128 / 64 & 11.3 / 8 & 16 / 16, within a bar & $+0.0064$ / $+0.0365$ & 3 \\
    text, $8\times512$, $T=32\mathrm{K}$ & 25M & 128 / 64 & 11.3 / 8 & 22.6 / 22.6 & $+0.0091$ / $+0.0440$ & 3 \\
    text, $8\times512$, $T=64\mathrm{K}$ & 25M & 128 & 11.3 & 22.6 & -- & 2 \\
    RNA, 1-/3-/5-mer$^\ddagger$ & 85M & 128 & 11.3 & 16/16/16 & $+0.0087$/$.0023$/$.0018$ & 3 \\
    RNA, 1-/3-/5-mer$^\ddagger$ & 85M & 64 & 8 & 16/11.3/13.45 & $+0.0374$/$.0090$/$.0040$ & 3 \\
    \bottomrule
  \end{tabular}
\end{table}

\paragraph{Design.}
A pre-registered experiment trained the reference recipe at three larger sizes
on seed 0: $12\times768$ (85M block parameters), $16\times1024$ (201M) and
$20\times1280$ (393M), each at 12 tokens per parameter as the recipe sizes
it, for 2,520, 5,376 and 4,980 steps. At $D=128$ each size carries the
three central grid points, $11.31$, 16 and $22.63$; at 85M and 201M a
$D=64$ arm carries $\sqrt{64}=8$ and 16. A later pre-registered
extension added the $D=64$ arm at 393M, and a second training seed of it at
201M, with the same recipe and probe. The 25M rung is seed 0 of the
head-dimension comparison in the main text. The 393M cells ran at a device
batch of 16 with twice the micro-batches, after running out of memory at
32 (the extension's from the start); the tokens per step are unchanged.
A later pre-registered pair, trained after the first version of this paper,
added one size above, $26\times1664$ (864M block parameters), sized by the
same recipe to 11.02B tokens in 10,510 steps of 1,048,576 tokens. It
carries $D=64$ only, at $\sqrt{64}=8$ and 16 on seed 0, because the
$D=128$ penalty sits near one bar and would need three seeds; its
registration predicted a penalty of $+0.004$ to $+0.007$. Each of its two
cells ran on four rented Hopper GPUs at a device batch of 8.
Table~\ref{tab:scale} gives every cell.

\begin{table}[ht]\centering
  \caption{The scale rung on seed 0, with a second seed at 201M for $D=64$ and the 864M pair (\bpb): the held-out loss at each scale trained, the penalty at the isotropic scale (loss at $\sqrt{D}$ minus loss at 16) and $\rhoinv$ at 16. The 25M rung is seed 0 of the head-dimension comparison.}
  \label{tab:scale}
  \small\setlength{\tabcolsep}{4pt}
  \begin{tabular}{lccccccc}\toprule
    size & $D$ & $s=8$ & $s=11.31$ & $s=16$ & $s=22.63$ & penalty at $\sqrt{D}$ & $\rhoinv(16)$ \\\midrule
    25M ($8\times512$) & 128 & -- & 0.95666 & 0.95482 & 0.95638 & $+0.0018$ & 1.03 \\
    85M ($12\times768$) & 128 & -- & 0.85784 & 0.85618 & 0.85688 & $+0.0017$ & 1.03 \\
    201M ($16\times1024$) & 128 & -- & 0.79036 & 0.78903 & 0.78986 & $+0.0013$ & 1.04 \\
    393M ($20\times1280$) & 128 & -- & 0.74356 & 0.74199 & 0.74237 & $+0.0016$ & 1.05 \\\midrule
    25M ($8\times512$) & 64 & 0.96585 & -- & 0.95529 & -- & $+0.0106$ & 1.08 \\
    85M ($12\times768$) & 64 & 0.86407 & -- & 0.85710 & -- & $+0.0070$ & 1.09 \\
    201M ($16\times1024$) & 64 & 0.79677 & -- & 0.78992 & -- & $+0.0068$ & 1.10 \\
    201M, seed 1 & 64 & 0.79598 & -- & 0.78987 & -- & $+0.0061$ & 1.11 \\
    393M ($20\times1280$) & 64 & 0.74963 & -- & 0.74325 & -- & $+0.0064$ & 1.12 \\
    864M ($26\times1664$) & 64 & 0.69615 & -- & 0.69099 & -- & $+0.0052$ & 1.12 \\
    \bottomrule
  \end{tabular}
\end{table}

\paragraph{The optimum stays at 16, and the penalty persists.}
At every size the $D=128$ loss is lowest at 16 of the three central
points, with $\rhoinv(16)$ of $1.03$, $1.03$, $1.04$ and $1.05$ from 25M to
393M, and a trained gap at 16 of $0.490$, $0.498$ and $0.500$ from 85M to
393M. The sharp neighbour's excess shrinks with size, $0.0016$, $0.0007$,
$0.0008$ and $0.0004$~\bpb{}, so at 393M the well's sharp side is flat to
well under a bar, while the isotropic scale on its blurry side keeps
costing $0.0018$, $0.0017$, $0.0013$ and $0.0016$. As the curvature of
\eqref{eq:penalty}, $w=2\,\mathrm{penalty}/\delta^2$ with
$\delta=\ln(16/\sqrt{128})$, that is $0.031$, $0.028$, $0.022$ and
$0.026$, or $1.00$, $0.91$, $0.72$ and $0.86$ times the 25M value: inside a
factor of two, with no monotone trend. At $D=64$ the isotropic scale costs
$0.0106$, $0.0070$, $0.0068$ and $0.0064$ at 25M, 85M, 201M and 393M,
each above one bar, and a second seed at 201M pays $0.0061$ (two-seed mean
$0.0065$). From 85M to 393M its curvature holds at $0.60$--$0.66$ times the
25M value. At 864M it costs $0.0052$, $2.2$ one-seed bars and inside the
registered range, with $\rhoinv$ of $1.12$ at 16 and $0.73$ at
$\sqrt{64}$; the trainer's own validation reads the same gap. Its
curvature, $0.49$ times the 25M value, sits below that range: at $D=64$ the
penalty narrows slowly with size, and is still paid at more than 30 times
the smallest size. On one
seed the pair claims the sign and the bar, not the third decimal. At 16 the narrow head trails the wide one by $0.0005$,
$0.0009$, $0.0009$ and $0.0013$, each under a bar. Read against
the rung's own curve of loss against size, the isotropic penalty is worth
about $2\%$ more block parameters at $D=128$ at every size, and $9$--$14\%$
at $D=64$ (a post-hoc reading; the local slope between neighbouring rungs).

\begin{revblock}
\paragraph{Three seeds for the penalty.}
A later pre-registered extension trained $\sqrt{D}$ and 16 on seeds 1 and
2 at every size for $D=128$, and at 393M for $D=64$, with the same recipe,
probe and sanity checks (Table~\ref{tab:scale3}). Within each seed the
two scales trained on the same machine. At $D=128$ the penalty reads
$0.0018$, $0.0014$ and $0.0016$ from 85M to 393M, each at or above the
three-seed bar of $0.0014$ (at 201M by $0.00002$). Pooled over the nine
gaps it is $0.0016$, every gap positive, against a nine-gap bar of
$0.0008$. At $D=64$ and 393M it reads $0.0061$. At every size the seeds
spread by less than a quarter of the penalty. The placements above, 16
against its neighbours, remain one seed.

\begin{table}[ht]\centering
  \caption{The penalty at the isotropic scale on three seeds (loss at
  $\sqrt{D}$ minus loss at 16, \bpb). Seed 0 is Table~\ref{tab:scale}'s.}
  \label{tab:scale3}
  \small\setlength{\tabcolsep}{4pt}
  \begin{tabular}{lcccccc}\toprule
    size & $D$ & seed 0 & seed 1 & seed 2 & mean & $\rhoinv(16)$ \\\midrule
    85M ($12\times768$) & 128 & $+0.0017$ & $+0.0019$ & $+0.0018$ & $+0.0018$ & 1.02--1.04 \\
    201M ($16\times1024$) & 128 & $+0.0013$ & $+0.0013$ & $+0.0016$ & $+0.0014$ & 1.04--1.05 \\
    393M ($20\times1280$) & 128 & $+0.0016$ & $+0.0015$ & $+0.0017$ & $+0.0016$ & 1.05 \\
    pooled, nine gaps & 128 & \multicolumn{3}{c}{nine of nine positive} & $+0.0016$ & -- \\\midrule
    393M ($20\times1280$) & 64 & $+0.0064$ & $+0.0058$ & $+0.0059$ & $+0.0061$ & 1.12 \\
    \bottomrule
  \end{tabular}
\end{table}
\end{revblock}

\section{Noise bars, the guard rule and the earlier sweeps}\label{app:bars}

\paragraph{The noise bar.}
Every comparison between trained cells is read against one bar,
$0.0024$~\bpb{} for a single cell, fixed before the first pre-registered
experiment on the current code. It comes from the earlier sweep, where one model's
held-out loss varied with a standard deviation of $0.0024$ across ten
evaluation windows, while the difference between two models read on the
same windows varied by only $0.0001$. We use it as the bar for one cell and
divide it by $\sqrt{n}$ for a mean over $n$ seeds, $0.0017$ for two and
$0.0014$ for three. Training-seed replicates on the current code sit
just below it: on the reference cell at $s=16$, three training seeds give a
standard deviation of $0.0021$ at $D=128$ and $0.0017$ at $D=64$, and a
seed moves a shape arm's whole well by $0.0006$ to $0.0030$
(\S\ref{app:shapes}). The bar is thus about one training-seed standard
deviation, and the paper treats differences within two bars as unresolved.
Every cell is read on the same 100 held-out batches, so a comparison
between cells carries training-seed noise but no difference in the
evaluation data.

\begin{revblock}
\paragraph{Frozen wells re-centre on the training scale.}
Freezing a trained model and sweeping $s$ at evaluation alone, the loss is
lowest at the scale the model was trained at in 11 of 11 cells: seven at
$D=128$ trained at $5.66$ to $45.25$, and four at $D\in\{32,512\}$. Forcing
$s=16$ at evaluation on a model trained at $5.66$ raises its loss from
$0.98$ to $2.21$ (one seed, 1,920 steps).
\end{revblock}

\paragraph{The guard rule.}
A cell is read only if it trained stably. The rule, registered with the
experiments on the current code: after the first 200 steps, no logged training
loss may exceed $1.5$ times the running minimum of the losses before it,
and a cell that breaks the rule is void and not read. No cell in the paper
broke it. Across the 272 guard readings in the committed score files the
largest ratio is $1.05$, on the 393M rung.

\paragraph{The earlier sweeps.}
Two further sweeps come from an earlier version of the same training
code and were not pre-registered; they ran on one training seed each, with
ten paired evaluation seeds per cell, and are marked $^\dagger$ where the
main text cites them. One is a head-dimension ladder at width 768 and depth
8, with $D$ from 8 to 256 and each rung trained at $\sqrt{D}$ and at 16,
plus a finer grid of 16 to 22 in steps of 2 at $D=32$ to $256$ in three
widths, 512, 768 and 1024; the other is a context scan over $T=512$, $1\mathrm{K}$
and $2\mathrm{K}$ at width 768, depth 8 and $D=64$. Section~\ref{sec:invariant} of
the main text also reads 39 held-out cells from earlier sweeps and eight
public checkpoints; there the probes, not the training runs, were
pre-registered. The earlier probe of the trained gap across head dimensions
cited there read the trunk-mean gap $\dqk$ at each head dimension's own
optimum, $s^*=16$: $0.522$, $0.502$ and $0.486$ at $D=32$, $64$ and $128$, a
$7\%$ change across a fourfold range of $D$, where the isotropic prior
predicts every cosine statistic to shrink as $1/\sqrt{D}$, a factor of two.

\section{The CORE comparison}\label{app:core}

\paragraph{Design.}
A pre-registered test asked whether the operating scale's loss advantage
reaches a downstream benchmark. It reads CORE \citep{li2024datacomp}: the
22 tasks of the DCLM evaluation suite, zero- and few-shot, each task's
accuracy centred on its random baseline and then averaged, with every item
of every task scored, 91,037 items per checkpoint, so the evaluation is
deterministic. All checkpoints already existed. Three pairs are read, each
the fixed scale 16 against the isotropic scale on the same model: at 201M
block parameters with $D=128$ (16 against $11.31$) and with $D=64$ (16
against 8), and at 393M with $D=128$, whose loss gains are $0.0013$,
$0.0068$ and $0.0016$~\bpb{} (\S\ref{app:scale}). Each reading's bar
combines an evaluation term, the standard error of the difference from a
paired bootstrap over items (2,000 resamples within each task), and a
training-seed term, the pooled standard deviation of CORE across three
seeds of four 25M cells:
$\text{bar}=\sqrt{\sigma_{\text{eval}}^2+2\sigma_{\text{seed}}^2}$. A pair
agrees with the loss if its difference is at least two bars in the loss's
direction, is reversed if it is at least two bars against it, and ties
otherwise. The test fails if any pair is reversed, passes if one agrees and
none is reversed, and is null if all three tie. A sanity check of the
evaluation on the first model comes first.

\paragraph{The readings.}
The sanity check passed on the 393M model at 16, with HellaSwag
zero-shot at $0.455$, PIQA $0.721$, ARC-Easy $0.657$ and LAMBADA $0.359$
against floors of $0.27$, $0.55$, $0.35$ and $0.10$, and its CORE, $0.190$,
sits well above chance. Tables~\ref{tab:core-cells} and~\ref{tab:core}
give every cell and every pair. The training-seed term is
$\sigma_{\text{seed}}=0.0079$ and the evaluation term $0.0054$--$0.0055$,
so every bar is $0.0124$, dominated by the seed term, which was measured at
25M and applied at 201M and 393M, as registered. The three differences,
CORE at 16 minus CORE at the isotropic scale, are $-0.0031$, $+0.0022$ and
$+0.0004$: all tie, and the test is null, as predicted before the run. At
these sizes CORE does not resolve loss gains of $0.0013$--$0.0068$~\bpb{}.
Reported without a verdict, the sharp neighbour, $22.63$ against 16, reads
$-0.0201$ at 201M ($1.6$ bars, where the loss also favours 16, by $0.0008$)
and $-0.0016$ at 393M.

\begin{table}[ht]\centering
  \caption{CORE of every checkpoint read (chance-centred, 22 tasks, all items). The 25M cells, on seeds 0, 1 and 2, set the training-seed term of the bar.}
  \label{tab:core-cells}
  \small\setlength{\tabcolsep}{5pt}
  \begin{tabular}{lcccc}\toprule
    model & $D$ & $s=\sqrt{D}$ & $s=16$ & $s=22.63$ \\\midrule
    201M ($16\times1024$) & 128 & 0.1731 & 0.1700 & 0.1499 \\
    201M ($16\times1024$) & 64 & 0.1427 & 0.1449 & -- \\
    393M ($20\times1280$) & 128 & 0.1899 & 0.1903 & 0.1887 \\\midrule
    25M ($8\times512$), seeds 0/1/2 & 128 & 0.058 / 0.077 / 0.079 & 0.058 / 0.070 / 0.071 & -- \\
    25M ($8\times512$), seeds 0/1/2 & 64 & 0.078 / 0.071 / 0.072 & 0.065 / 0.069 / 0.079 & -- \\
    \bottomrule
  \end{tabular}
\end{table}

\begin{table}[ht]\centering
  \caption{The three registered pairs: the loss gain of 16 over the isotropic scale (\bpb), the CORE difference (16 minus the isotropic scale), its evaluation standard error, the bar and the reading at two bars.}
  \label{tab:core}
  \small\setlength{\tabcolsep}{5pt}
  \begin{tabular}{lccccc}\toprule
    pair & loss gain & $\Delta$CORE & $\sigma_{\text{eval}}$ & bar & reading \\\midrule
    201M, $D=128$ (16 vs 11.31) & $+0.0013$ & $-0.0031$ & 0.0054 & 0.0124 & tie \\
    201M, $D=64$ (16 vs 8) & $+0.0068$ & $+0.0022$ & 0.0055 & 0.0124 & tie \\
    393M, $D=128$ (16 vs 11.31) & $+0.0016$ & $+0.0004$ & 0.0055 & 0.0124 & tie \\
    \bottomrule
  \end{tabular}
\end{table}

\paragraph{The earlier code's reading.}
The earlier version of the code$^\dagger$ read CORE on eight head-dimension
pairs at depth 8, with five evaluation seeds of up to 500 items per task.
The difference matched the loss's direction on one pair, went against it on
three and tied on four, with evaluation noise in the difference 50 to 90
times the loss's. Those readings were judged against evaluation noise
alone; the training-seed term that dominates this test's bar was not part
of them. Read after the fact, every one of the eight differences except the
single agreement, $0.0142$, is smaller than the training-seed spread of a
difference measured here, $\sqrt2\,\sigma_{\text{seed}}=0.0111$.

\section{The resolution as a diagnostic}\label{app:diagnostic}
The raw scale says little on its own: public checkpoints run at learned
scales from 11 to 73 and hold nearly the same margin
(\S\ref{app:placements}). The resolution $\rhoinv$ says where a model sits
relative to the half-mass threshold, and one forward pass over held-out data
reads it. On text, $\rhoinv$ rises with $s$ in every well, every optimum
at 512 to 2K tokens reads at least $1.00$ (at 8K tokens the $D=128$ optimum reads $0.98$), and every model we trained that read $\rhoinv$ below
$0.90$ sat on the steep side of its well, below its operating scale. The
canonical scale reads $0.84$ at $D=128$ and $0.70$ at $D=64$. On text, a
reading below the band $[0.90, 1.25]$ therefore flags a scale too low for
the heads. It is a flag, not a verdict: the rule is read from our own wells,
and it does not carry to RNA at $D=64$, whose optimum over 3-mers itself
reads $0.83$--$0.84$ (Table~\ref{tab:ladder}).

\begin{revblock}
\section{The margin's two controls}\label{app:margin}
The normalized margin of \S\ref{sec:invariant} compares the top key with
the mean of its competitors. Two controls bound what it measures; both were
registered and run before the paper's first version.

\paragraph{The dispersion-corrected margin.}
For each query row we replace the competitors' mean logit by their
log-mean-exp at the model's own scale,
\[
  \Delta_{\mathrm{soft}} = \max_j \cos\theta_{ij}
  - \frac1s\ln\!\Big(\frac{1}{|J|}\sum_{j\ne j^*} e^{\,s\cos\theta_{ij}}\Big),
  \qquad
  \rho_{\mathrm{soft}} = \frac{s\,\Delta_{\mathrm{soft}}}{\ln(T-1)},
\]
which equals $\rhoinv$ for equal competitors and is exact for any spread:
$\rho_{\mathrm{soft}}=1$ is where the top key takes half the attention. At
the optimum of 26 current-code text wells (the 18 of the shape ladder, the
scale rung's six seed-0 cells at 16, and the reference wells at $D=64$ and 128),
$\rho_{\mathrm{soft}}$ reads $0.707$--$0.780$, with a coefficient of
variation of $0.028$ against $0.047$ for $\rhoinv$ over the same wells. The
top-key mass reads $0.27$--$0.37$, with a mean of $0.30$. The top key
therefore holds well under half the attention at every optimum, and the
correction moves the level, not the regularity.

Table~\ref{tab:softwell} sets the corrected margin against the loss well at
2K tokens. Below the optimum it rises steeply with the scale, as the
loss falls: $+0.23$ and $+0.21$ over three grid steps, while the loss falls
by $0.026$ and $0.025$~\bpb{}. Above the optimum it moves by $0.05$, while
the loss rises $3.6$ and $4.9$ times less than it fell. Its log-slope above
16 is $0.059$ and $0.057$, against $0.72$ and $0.53$ for $\rhoinv$, and its
slope at the optimum is $0.22$ of $\rhoinv$'s. A pre-registered re-probe
of seeds 1 and 2 at all seven points repeats the pattern on every seed at
both head dimensions: a rise of $0.21$--$0.22$ below the optimum against a
move of $0.04$--$0.06$ above it, a ratio of $3.7$ to $5.8$ over the six
seed and head-dimension pairs ($\rho_{\mathrm{soft}}(16)$ of $0.70$--$0.72$).
So it follows the steep side of the well, where $\sqrt{D}$ sits, saturates
above it, and cannot locate the optimum.

\begin{table}[ht]\centering
  \caption{The loss well at 2K tokens against both margins (the reference
  model; loss above the loss at 16, three-seed means; $\rhoinv$ three-seed;
  $\rho_{\mathrm{soft}}$ seed 0, from the re-probe that added the channel).}
  \label{tab:softwell}
  \small\setlength{\tabcolsep}{4pt}
  \begin{tabular}{lccccccc}\toprule
    $s$ & 5.66 & 8 & 11.31 & 16 & 22.63 & 32 & 45.25 \\\midrule
    $D=64$: loss & $+0.0265$ & $+0.0094$ & $+0.0025$ & 0 & $+0.0014$ & $+0.0036$ & $+0.0074$ \\
    \quad $\rhoinv$ & 0.55 & 0.69 & 0.87 & 1.07 & 1.28 & 1.60 & 2.27 \\
    \quad $\rho_{\mathrm{soft}}$ & 0.48 & 0.57 & 0.65 & 0.71 & 0.73 & 0.74 & 0.76 \\
    $D=128$: loss & $+0.0249$ & $+0.0093$ & $+0.0021$ & 0 & $+0.0004$ & $+0.0021$ & $+0.0051$ \\
    \quad $\rhoinv$ & 0.56 & 0.70 & 0.84 & 1.02 & 1.20 & 1.39 & 1.85 \\
    \quad $\rho_{\mathrm{soft}}$ & 0.51 & 0.59 & 0.67 & 0.72 & 0.74 & 0.75 & 0.76 \\
    \bottomrule
  \end{tabular}
\end{table}

On checkpoints from the earlier version of the code$^\dagger$, the same
reading is as stable across context ($0.77$, $0.74$ and $0.71$ at $T=512$,
1K and 2K, against $1.16$, $1.11$ and $1.07$ for $\rhoinv$) and across six
architectures (CV $0.022$ against $0.025$). The top-key mass, by contrast,
falls from $0.40$ to $0.28$ over the same contexts, so it is the margin
rather than the mass that holds.

\paragraph{The shuffled-key null.}
We repeat the probe with the query--key pairing destroyed: each query is
scored against keys drawn from a different sequence, under the same mask
and exclusions. On ten checkpoints of the earlier version of the
code$^\dagger$ the null reproduces $95.96$--$98.92\%$ of $\dqk$ (median
$97.8\%$). On five public models it reproduces $87.2$--$100.2\%$ (median
$96.5\%$). On one earlier-code family read at three scales, the
content-specific share, one minus the null's fraction, falls as the scale
sharpens: $4.0\%$ at $s=12$, $2.0\%$ at 16 and $1.3\%$ at 20. On the
current code, on 18 checkpoints of the reference model (three seeds at
$s=11.31$, 16 and $22.63$, both head dimensions; pre-registered), the null
reproduces $95.2$--$99.2\%$ of $\dqk$ (median $97.6\%$), and the
content-specific share falls the same way on every seed: $4.4\%$ at
$11.31$, $2.5\%$ at 16 and $1.4\%$ at $22.63$ on average. So $\dqk$
measures the spread of query--key cosines, which sets how concentrated
attention is, rather than the retrieval of a relevant key. We make no
retrieval claim.
\end{revblock}

\begin{revblock}
\section{Long context}\label{app:context}

\paragraph{Design.}
The reference model ($8\times512$, 25M block parameters, 1,920 steps of
256K tokens) was trained with only the context changed, at $T=8\mathrm{K}$ and
$32\mathrm{K}$, rotary base 100,000. The device batch holds 64K tokens per
micro-batch, so every step is four micro-batches at the recipe's rates and
schedule. $D=64$ runs at $\{8, 11.31, 16, 22.63\}$ and $D=128$ at $\{11.31,
16, 22.63, 32\}$. Every rule and prediction was committed before the first
cell of its run, and every amendment before the cells it governs. Each placement
is read at the one-seed bar of $0.0024$: the optimum stays at 16 if 16 is the
argmin, is unresolved if another point beats 16 by less than the bar, and
moves if by more. An unresolved or moved optimum triggers seed 1 at the arm's two
lowest points, read on the two-seed mean at $0.0024/\sqrt2=0.0017$. At
32K tokens the probe reads one row per batch, 16 batches: the same
number of probed positions as at 8K. A later pre-registered extension
brought every placement to three seeds (seed 2 at 32K tokens, seeds 1
and 2 of the whole bracket at 8K, seed 2 on single documents), read on
the three-seed mean at $0.0024/\sqrt3=0.0014$. It also trained $D=128$ at
64K tokens, one row per micro-batch, at $\{16, 22.63, 32\}$ on two
seeds, with the prediction fixed beforehand that the log rule below gives
the optimum. The probe does not fit in memory at that context, so that run
is read by loss alone.

\paragraph{Packed rows and single documents.}
Rows are best-fit packed from about 11 documents with no document mask. At
8K tokens only $7.8\%$ of positions have more than 2K tokens of their
own document behind them, so the packed runs test the scale against many
competing keys, mostly from other documents. A third run at 8K tokens
trains and evaluates on single ClimbMix documents of at least 8,193 tokens,
one per row from its start, so every key comes from the query's own
document. Loss is not comparable across contexts or between packed and
single-document rows, because the text mix differs; placements, penalties
and margins are.

\begin{table}[ht]\centering
  \caption{The scale at long context (loss above the same seed's loss at 16,
  \bpb{}; three-seed means except where marked; $\rhoinv$ at 16). Bold: the
  placement.}
  \label{tab:context}
  \small\setlength{\tabcolsep}{3pt}
  \begin{tabular}{llccccccc}\toprule
    run & $D$ & 8 & 11.31 & 16 & 22.63 & 32 & placement & $\rhoinv(16)$ \\\midrule
    8K packed & 64 & $+0.0197$ & $+0.0048$ & 0 & $+0.0010$ & -- & \textbf{16} (stays) & 1.00 \\
     & 128 & -- & $+0.0049$ & 0 & $+0.0010$ & $+0.0019$ & \textbf{16} (stays) & 0.97 \\
    8K single documents & 64 & $+0.0365$ & $+0.0088^{1}$ & 0 & $-0.0008$ & -- & unresolved & 0.94 \\
     & 128 & -- & $+0.0064$ & 0 & $-0.0013$ & $-0.0001$ & unresolved & 0.91 \\
    32K packed & 64 & $+0.0440$ & $+0.0119^{1}$ & 0 & $-0.0028$ & $-0.0023^{1}$ & \textbf{22.63} (moves) & 0.91 \\
     & 128 & -- & $+0.0091$ & 0 & $-0.0019$ & $-0.0006$ & \textbf{22.63} (moves) & 0.90 \\
    64K packed & 128 & -- & -- & 0 & $-0.0036^{2}$ & $-0.0018^{2}$ & \textbf{22.63} (moves) & -- \\
    \bottomrule
  \end{tabular}
  \\[2pt]{\footnotesize $^{1}$ seed 0 only. $^{2}$ two seeds; loss only.}
\end{table}

\paragraph{Placements.}
At 8K tokens in packed rows, 16 is the argmin at both head dimensions on
three seeds. On single documents, 16 is within three-seed noise of the best
at both, leaning toward $22.63$ by $0.0008$ and $0.0013$. Seed 0's shift at
$D=128$, to 32, did not repeat, and $45.25$ closes the bracket ($+0.0062$
over 32 on seed 0). At 32K tokens the optimum is $22.63$ at both head
dimensions on three seeds, by $0.0028$ and $0.0019$. At $D=128$ seed 1
alone reads $0.0006$, inside its noise, and seeds 0 and 2 read $0.0036$ and
$0.0015$. At $D=64$, $32$ sits $0.0004$ above $22.63$ on seed 0, closing the
bracket. At 64K tokens $22.63$ beats 16 by $0.0036$ on two seeds, and
32 by $0.0017$: the well's floor stays at $22.63$, with 32 now also below
16. Of the 22 predictions registered for the first runs, 18 held; the four
misses all concern single documents, and two of them had the mechanism
backwards: the gap at 16 is narrower on a single document, not wider. The
six registered for the extension's context cells all held.

\paragraph{The penalty and the head-size term.}
On three seeds throughout, the isotropic penalty against 16 grows with
context at about $1.5\times$ per doubling, as in the earlier scan:
$0.0197$ and $0.0049$ at 8K tokens, and $0.044$ and $0.009$ at 32K,
$4.7\times$ and $4.4\times$ their 2K-token values. The difference between
the two head dimensions' penalties, the term a 64-against-128 comparison
inherits from $\sqrt{D}$, is $0.0073$ at 2K tokens, $0.0148$ at 8K
and $0.035$ at 32K. At the optimal scale the narrow head trails the wide
one by $0.0000$ at 2K tokens, $0.0018$ at 8K, $0.0066$ on single
documents and $0.0028$ at 32K. Under $\sqrt{D}$ it trails by $0.039$ at
32K, so the fixed scale removes $93\%$ of the apparent gap.

\paragraph{Margins, and a post-hoc reading.}
$\rhoinv(16)$ falls with the context: $1.08$ and $1.03$ at 2K tokens
(seed 0, the target below), and on three seeds $1.00$ and $0.97$ at 8K
(inside the band registered before the first run) and $0.91$ and $0.90$ at
32K. At the 32K-token optimum it reads $1.13$ and $1.10$. Post hoc,
interpolating the three-seed $\rhoinv$ in $(\ln s, \ln \rhoinv)$ between
the bracket points, the scale that restores the 2K-token margin is
$18.3$ and $17.8$ at 8K tokens packed, $20.9$ and $20.5$ on single
documents, and $20.9$ and $20.3$ at 32K. Its nearest grid point is the
measured optimum, or the lean, in all three runs. Scaling 16 by
$\ln(T-1)/\ln 2047$ gives $18.9$ and $21.8$ and matches the packed runs,
but it cannot separate packed from single-document rows. Neither reading
was registered for these runs. The second was then registered for 64K
tokens, where it gives $16\ln 65535/\ln 2047\approx23.3$, nearest $22.63$,
the measured optimum.
\end{revblock}

\begin{revblock}
\section{Learnable per-channel gains, and newer public models}\label{app:gains}

\paragraph{Design.}
We add a learnable per-channel gain to the normalized queries and keys: one
$[D]$ vector per layer for queries and one for keys, shared across heads as
in Qwen3, initialized to 1, in the AdamW group without weight decay. Gains
are held in fp32. The reference recipe is unchanged. $D=64$ runs at
$\{8, 11.31, 16, 22.63\}$ and $D=128$ at $\{11.31, 16, 22.63, 32\}$ on seed
0, then seeds 1 and 2 at $\sqrt{D}$ and 16. The effective scale is
$s_{\mathrm{eff}}=s\cdot\overline{g_q g_k}$, and the participation ratio
$(\sum_c w_c)^2/(D\sum_c w_c^2)$ of the channel weights $w=g_q\odot g_k$ is
1 for uniform gains.

\begin{table}[ht]\centering
  \caption{Learnable per-channel gains (\bpb{}). Top: seed 0 across the
  grid. Bottom: three seeds at $\sqrt{D}$ and 16 (bar $0.0014$).}
  \label{tab:gains}
  \small\setlength{\tabcolsep}{4pt}
  \begin{tabular}{llccccc}\toprule
    $D$ & $s$ & gained & gain-free & $s_{\mathrm{eff}}$ & $\rhoinv$ & PR \\\midrule
    64 & 8 & 0.95553 & 0.96585 & 18.3 & 1.16 & 0.97 \\
    64 & 11.31 & 0.95594 & 0.95904 & 19.0 & 1.20 & 0.96 \\
    64 & 16 & 0.95566 & 0.95529 & 19.6 & 1.21 & 0.96 \\
    64 & 22.63 & 0.95624 & 0.95638 & 20.1 & 1.21 & 0.96 \\
    128 & 11.31 & 0.95442 & 0.95666 & 20.1 & 1.17 & 0.97 \\
    128 & 16 & 0.95531 & 0.95482 & 21.0 & 1.19 & 0.97 \\
    128 & 22.63 & 0.95645 & 0.95638 & 21.9 & 1.19 & 0.96 \\
    128 & 32 & 0.95674 & 0.95808 & 22.7 & 1.20 & 0.96 \\\midrule
    \multicolumn{2}{l}{three seeds} & \multicolumn{2}{c}{$\sqrt{D}$ penalty, gained / free} & \multicolumn{3}{c}{gain effect at 16} \\
    64 & & \multicolumn{2}{c}{$-0.0010$ / $+0.0094$} & \multicolumn{3}{c}{$+0.0004$} \\
    128 & & \multicolumn{2}{c}{$-0.0013$ / $+0.0021$} & \multicolumn{3}{c}{$+0.0008$} \\
    \bottomrule
  \end{tabular}
\end{table}

\paragraph{The gains absorb the scale.}
Across the grid the gained losses span $0.0007$ at $D=64$ and $0.0023$ at
$D=128$, against $0.0106$ and $0.0033$ without gains. The isotropic penalty
vanishes on three seeds: the gained $\sqrt{D}$ cell sits below the gained
16 on all six seed pairs, by $0.0001$ to $0.0018$, under the bar on the
means. At 16 the gains are neutral. From every starting scale the
effective scale lands at 18--23. Starting scales spread over $2.8\times$
end within $10$--$13\%$ of each other, and from $\sqrt{D}$ the two head
dimensions end $10\%$ apart, where $\sqrt{D}$ is $41\%$ apart. The gains
stay nearly uniform (participation ratio $0.96$--$0.98$, no negative
weight) and act as a per-layer scale that rises with depth: at $D=128$,
$s=16$, from $16.6$ in the first layer to $23.7$ in the seventh. The mean
channel weight scales inversely with $s$ ($2.29$ at 8, $0.71$ at 32), so the
product, not $s$, is what training sets. Every gained cell reads $\rhoinv$
$1.16$--$1.21$, the sharp side where a learnable global scale also settles.
Two of six predictions held; the other four erred in the same direction,
the gains absorbing more than predicted. The run used one gain rate (AdamW
$0.003$) and gains shared across heads. A normalization spanning all heads,
as in OLMo-2, was not trained.

\paragraph{Newer public models.}
The public-model probe of \supp{app:placements}, with its frozen constants,
was generalized to read each layer's own logit scale, sliding-window and
hybrid layers, and the gains. It reproduces its two earlier readings
exactly (Qwen3-0.6B $\rhoinv$ $1.2509$; OLMo-2 1B $1.1260$).
Table~\ref{tab:n3} reads four newer releases at 8K tokens, observationally.
Gemma 4's stored query and key norm weights are constant across channels in
all 60 text layers, and they multiply to $D\,g_q g_k=31.9$--$32.1$ at
$D=256$ and $512$. So every layer runs cosine attention at one effective
scale, 32, whatever its head dimension.

\begin{table}[ht]\centering
  \caption{Newer QK-normalized releases (mid-depth layers; $\rhoinv$ per
  layer type in parentheses, full / sliding; PR the participation ratio of
  $g_q\odot g_k$; cos the cosine between gained and gain-free vectors).}
  \label{tab:n3}
  \small\setlength{\tabcolsep}{3pt}
  \begin{tabular}{lccccccc}\toprule
    model & layers (full/sliding) & $s_{\mathrm{eff}}$ & $\dqk$ & $\rhoinv$ & PR & cos q / k & $\|q\|$ CV \\\midrule
    OLMo-3 7B & 8 / 24 & 13.0 & 0.63 & 1.00 (0.94 / 1.02) & 0.69 & 0.94 / 0.96 & 0.109 \\
    OLMo-3 32B & 16 / 48 & 11.8 & 0.73 & 1.06 (0.99 / 1.09) & 0.58 & 0.94 / 0.95 & 0.108 \\
    Qwen3.5-9B & 8 / -- (24 linear) & 33.6 & 0.31 & 1.16 & 0.97 & 0.91 / 0.97 & 0.058 \\
    Gemma 4 31B & 10 / 50 & 32.0 & 0.33 & 1.47 (1.07 / 1.55) & 1.00 & 1.00 / 1.00 & 0.001 \\
    \bottomrule
  \end{tabular}
\end{table}
\end{revblock}

\begin{revblock}
\section{The recipe's learning rate, precision and decay}\label{app:rate}

\paragraph{Design.}
Every grid in the paper trains both arms on one optimizer recipe (Muon for
the matrices, AdamW for the embedding and output layers), which came with
the training code and was never tuned for this block, at either scale. A
pre-registered test examines three parts of it on the reference cell of
\S\ref{sec:constant} (8 layers of width 512, 25M block parameters, 2K
tokens, 1,920 steps), on seeds 0, 1 and 2. \emph{Rate:} the matrix,
embedding and output rates, multiplied together by
$M\in\{1,\sqrt2,2,2\sqrt2\}$, at $s\in\{\sqrt{D},16\}$ for $D\in\{128,64\}$,
and at $s=22.63$ for $D=128$, $M\in\{1,2\}$. \emph{Precision:} the recipe
holds every parameter in bf16; fp32 master weights under bf16 compute, at
$D=128$, $M\in\{1,2\}$. \emph{Decay:} the recipe's nominal weight decay on
the embedding and output layers is applied as its own bf16 multiply, and the
step it asks for is below half a bf16 unit in the last place in every recipe
of this paper, so it never acted; one arm makes it act ($D=128$, $M=1$). That is 72
cells. These cells trained on rented Hopper GPUs, one cell per GPU, and every
seed-paired comparison on one machine.

\begin{table}[ht]\centering
  \caption{The learning rate (\bpb{}, three-seed means; $M$ multiplies all
  three rates; bar $0.0014$). The penalty is $\sqrt{D}$ minus 16 at the same
  rate.}
  \label{tab:rate}
  \small\setlength{\tabcolsep}{5pt}
  \begin{tabular}{llcccc}\toprule
    $D$ & & $\times1$ & $\times1.41$ & $\times2$ & $\times2.83$ \\\midrule
    128 & $\sqrt{128}$ & 0.95960 & 0.95523 & 0.95273 & 0.95135 \\
        & 16           & 0.95666 & 0.95152 & 0.94949 & 0.94856 \\
        & penalty      & $+0.0029$ & $+0.0037$ & $+0.0032$ & $+0.0028$ \\\midrule
    64  & $\sqrt{64}$  & 0.96635 & 0.96156 & 0.95857 & 0.95842 \\
        & 16           & 0.95769 & 0.95245 & 0.95065 & 0.94972 \\
        & penalty      & $+0.0087$ & $+0.0091$ & $+0.0079$ & $+0.0087$ \\
    \bottomrule
  \end{tabular}
\end{table}

\paragraph{Retuning the rate does not rescue $\sqrt{D}$.}
The penalty is flat in the rate across a $2.8\times$ range, and all 24
seed-paired gaps are positive. With each arm at its own best rate,
$\sqrt{D}$ costs $+0.0028$~\bpb{} at $D=128$ (seeds $+0.0018$, $+0.0037$,
$+0.0028$) and $+0.0087$ at $D=64$ ($+0.0077$, $+0.0089$, $+0.0095$), within
$5\%$ of the penalty at the recipe's rate. Tuning gains every arm about
$0.008$, the same for both arms to $0.0002$: the recipe's rate is low, by
the same amount for both. The best rate is the grid's end, $\times2.8$, for
all four arms, so the optimum lies at or beyond it; parabolas in $\log_2 M$
put their vertices at $\times2.5$ to $\times3.2$, and the last step gains
less than the bar for every arm. The rate does not move the scale: at
$D=128$, $22.63$ ties 16 at $\times1$ ($+0.0001$) and at $\times2$
($-0.0001$).

\paragraph{Precision and decay.}
fp32 master weights lower both arms by $0.0027$ at $\times1$ and by
$0.0022$--$0.0023$ at $\times2$, and leave the penalty at $+0.0029$ and
$+0.0032$, positive on three seeds each. They keep $94$--$95\%$ of the gain
from doubling the rate, so the rate helps because it is low, not because
bf16 rounds small updates away. Making the decay act moves each arm by
$-0.0002$ and the penalty by less than $0.0001$.

\paragraph{Hardware.}
The bf16 $\times1$ cells repeat cells of the main grid on other hardware. A
single cell moves by up to $0.0034$, about one single-cell bar, and the
mean by $+0.0002$. Seed-paired arms move together, so the penalty keeps its
size: $+0.0029$ here against $+0.0021$ in the main grid at $D=128$, and
$+0.0087$ against $+0.0094$ at $D=64$. No comparison in this section crosses
machines. Seven of ten pre-registered predictions held. The three misses:
at $D=64$, $\sqrt{D}$'s best rate is not a step above 16's; the gain from doubling
the rate is not carried by precision; and two cells moved across machines
by more than a single-cell bar.
\end{revblock}

\begin{revblock}
\section{The attention layer and the resolution as pseudo-code}\label{app:code}
The method changes one line of a standard decoder-only transformer. In
PyTorch-style pseudo-code, one attention layer reads:
{\small
\begin{verbatim}
def attention(x, W_qkv, W_o, rope, s=16.0):
    # x: [B, T, d_model]; H heads of dimension D
    q, k, v = (x @ W_qkv).view(B, T, 3, H, D).unbind(dim=2)
    q, k = rope(q), rope(k)               # rotations keep the norms
    q = q / q.norm(dim=-1, keepdim=True)  # unit queries, no gain
    k = k / k.norm(dim=-1, keepdim=True)  # unit keys, no gain
    q, k, v = (t.transpose(1, 2) for t in (q, k, v))  # [B, H, T, D]
    o = F.scaled_dot_product_attention(
        q, k, v, is_causal=True, scale=s) # s = 16, not 1/sqrt(D)
    return o.transpose(1, 2).reshape(B, T, H * D) @ W_o
\end{verbatim}}
\noindent Setting \texttt{s = D ** 0.5} recovers canonical attention on
gainless RMS-normalized queries and keys (\S\ref{sec:method}). Under
gainless RMSNorm in place of the unit normalization, the inner products are
$D\cos\theta$, so pass \texttt{scale = 16 / D}. Nothing else in the model
changes, and no parameters or compute are added.

The resolution $\rhoinv$ of \eqref{eq:rho} reads the same unit queries and
keys, layer by layer, on one forward pass:
{\small
\begin{verbatim}
def resolution(q, k, s):
    # q, k: unit queries and keys of one layer, [B, H, T, D]
    T = q.shape[2]
    cos = q @ k.transpose(-1, -2)                     # [B, H, T, T]
    seen = torch.ones(T, T, dtype=torch.bool).tril()  # key j <= query i
    top = cos.masked_fill(~seen, float("-inf")).amax(dim=-1)
    n = seen.sum(dim=-1)                              # keys seen by i
    rest = cos.masked_fill(~seen, 0.0).sum(dim=-1) - top
    rest = rest / (n - 1).clamp(min=1)                # mean of the rest
    gap = (top - rest)[..., n - 1 >= 8]               # >= 8 competitors
    return s * gap.mean() / math.log(T - 1)
\end{verbatim}}
\noindent The reported $\rhoinv$ averages this over layers, on 16 held-out
batches of four sequences (\S\ref{sec:invariant}). On text, a reading below
$0.90$ flags a scale too low for the heads (\supp{app:diagnostic}).
\end{revblock}

\end{document}

%% file: math_commands.tex
\usepackage{amsmath,amsfonts,bm}

\def\eqref#1{equation~\ref{#1}}

\def\1{\bm{1}}

\DeclareMathAlphabet{\mathsfit}{\encodingdefault}{\sfdefault}{m}{sl}
\SetMathAlphabet{\mathsfit}{bold}{\encodingdefault}{\sfdefault}{bx}{n}

%% file: acuity_arxiv.bbl
\begin{thebibliography}{28}
\providecommand{\natexlab}[1]{#1}
\providecommand{\url}[1]{\texttt{#1}}
\expandafter\ifx\csname urlstyle\endcsname\relax
  \providecommand{\doi}[1]{doi: #1}\else
  \providecommand{\doi}{doi: \begingroup \urlstyle{rm}\Url}\fi

\bibitem[Bhojanapalli et~al.(2020)Bhojanapalli, Yun, Rawat, Reddi, and
  Kumar]{bhojanapalli2020lowrank}
Srinadh Bhojanapalli, Chulhee Yun, Ankit~Singh Rawat, Sashank Reddi, and Sanjiv
  Kumar.
\newblock Low-rank bottleneck in multi-head attention models.
\newblock In \emph{International Conference on Machine Learning}, volume 119 of
  \emph{Proceedings of Machine Learning Research}, pp.\  864--873, 2020.

\bibitem[Chiang \& Cholak(2022)Chiang and Cholak]{chiang2022overcoming}
David Chiang and Peter Cholak.
\newblock Overcoming a theoretical limitation of self-attention.
\newblock In \emph{Proceedings of the 60th Annual Meeting of the Association
  for Computational Linguistics (Volume 1: Long Papers)}, pp.\  7654--7664,
  2022.
\newblock \doi{10.18653/v1/2022.acl-long.527}.

\bibitem[Dehghani et~al.(2023)Dehghani, Djolonga, Mustafa,
  et~al.]{dehghani2023vit22b}
Mostafa Dehghani, Josip Djolonga, Basil Mustafa, et~al.
\newblock Scaling vision transformers to 22 billion parameters.
\newblock In \emph{International Conference on Machine Learning}, volume 202 of
  \emph{Proceedings of Machine Learning Research}, pp.\  7480--7512, 2023.

\bibitem[Deng et~al.(2019)Deng, Guo, Xue, and Zafeiriou]{deng2019arcface}
Jiankang Deng, Jia Guo, Niannan Xue, and Stefanos Zafeiriou.
\newblock {ArcFace}: Additive angular margin loss for deep face recognition.
\newblock In \emph{Proceedings of the IEEE/CVF Conference on Computer Vision
  and Pattern Recognition (CVPR)}, 2019.

\bibitem[Diao et~al.(2025)Diao, Yang, Fu, Dong, Su, et~al.]{diao2025climb}
Shizhe Diao, Yu~Yang, Yonggan Fu, Xin Dong, Dan Su, et~al.
\newblock {Nemotron-CLIMB}: Clustering-based iterative data mixture
  bootstrapping for language model pre-training.
\newblock In \emph{Advances in Neural Information Processing Systems},
  volume~38, 2025.
\newblock Datasets and Benchmarks Track.

\bibitem[Henry et~al.(2020)Henry, Dachapally, Pawar, and Chen]{henry2020qknorm}
Alex Henry, Prudhvi~Raj Dachapally, Shubham~Shantaram Pawar, and Yuxuan Chen.
\newblock Query-key normalization for transformers.
\newblock In \emph{Findings of the Association for Computational Linguistics:
  EMNLP 2020}, pp.\  4246--4253, 2020.
\newblock \doi{10.18653/v1/2020.findings-emnlp.379}.

\bibitem[Hoffmann et~al.(2022)Hoffmann, Borgeaud, Mensch,
  et~al.]{hoffmann2022chinchilla}
Jordan Hoffmann, Sebastian Borgeaud, Arthur Mensch, et~al.
\newblock Training compute-optimal large language models.
\newblock \emph{arXiv preprint arXiv:2203.15556}, 2022.

\bibitem[Kaplan et~al.(2020)Kaplan, McCandlish, Henighan, Brown, Chess, Child,
  Gray, Radford, Wu, and Amodei]{kaplan2020scaling}
Jared Kaplan, Sam McCandlish, Tom Henighan, Tom~B. Brown, Benjamin Chess, Rewon
  Child, Scott Gray, Alec Radford, Jeffrey Wu, and Dario Amodei.
\newblock Scaling laws for neural language models.
\newblock \emph{arXiv preprint arXiv:2001.08361}, 2020.

\bibitem[Li et~al.(2024)Li, Fang, Smyrnis, Ivgi, Jordan,
  et~al.]{li2024datacomp}
Jeffrey Li, Alex Fang, Georgios Smyrnis, Maor Ivgi, Matt Jordan, et~al.
\newblock {DataComp-LM}: In search of the next generation of training sets for
  language models.
\newblock In \emph{Advances in Neural Information Processing Systems},
  volume~37, 2024.
\newblock Datasets and Benchmarks Track.

\bibitem[Liu et~al.(2022)Liu, Hu, Lin, Yao, Xie, Wei, Ning, Cao, Zhang, Dong,
  Wei, and Guo]{liu2022swinv2}
Ze~Liu, Han Hu, Yutong Lin, Zhuliang Yao, Zhenda Xie, Yixuan Wei, Jia Ning, Yue
  Cao, Zheng Zhang, Li~Dong, Furu Wei, and Baining Guo.
\newblock Swin transformer {V2}: Scaling up capacity and resolution.
\newblock In \emph{IEEE/CVF Conference on Computer Vision and Pattern
  Recognition}, pp.\  12009--12019, 2022.

\bibitem[Liu et~al.(2024)Liu, Zhao, Iandola, Lai, Tian, Fedorov, Xiong, Chang,
  Shi, Krishnamoorthi, Lai, and Chandra]{liu2024mobilellm}
Zechun Liu, Changsheng Zhao, Forrest Iandola, Chen Lai, Yuandong Tian, Igor
  Fedorov, Yunyang Xiong, Ernie Chang, Yangyang Shi, Raghuraman Krishnamoorthi,
  Liangzhen Lai, and Vikas Chandra.
\newblock {MobileLLM}: Optimizing sub-billion parameter language models for
  on-device use cases.
\newblock In \emph{International Conference on Machine Learning}, volume 235 of
  \emph{Proceedings of Machine Learning Research}, pp.\  32431--32454, 2024.

\bibitem[Loshchilov et~al.(2025)Loshchilov, Hsieh, Sun, and
  Ginsburg]{loshchilov2024ngpt}
Ilya Loshchilov, Cheng-Ping Hsieh, Simeng Sun, and Boris Ginsburg.
\newblock {nGPT}: Normalized transformer with representation learning on the
  hypersphere.
\newblock In \emph{International Conference on Learning Representations}, 2025.

\bibitem[Nakanishi(2025)]{nakanishi2025ssmax}
Ken~M. Nakanishi.
\newblock Scalable-softmax is superior for attention.
\newblock \emph{arXiv preprint arXiv:2501.19399}, 2025.

\bibitem[{OLMo Team}(2025)]{olmo2025olmo2}
{OLMo Team}.
\newblock 2 {OLMo} 2 {Furious}.
\newblock \emph{arXiv preprint arXiv:2501.00656}, 2025.

\bibitem[{Qwen Team}(2025)]{qwen2025qwen3}
{Qwen Team}.
\newblock Qwen3 technical report.
\newblock \emph{arXiv preprint arXiv:2505.09388}, 2025.

\bibitem[Su et~al.(2021)Su, Lu, Pan, Murtadha, Wen, and Liu]{su2021roformer}
Jianlin Su, Yu~Lu, Shengfeng Pan, Ahmed Murtadha, Bo~Wen, and Yunfeng Liu.
\newblock {RoFormer}: Enhanced transformer with rotary position embedding.
\newblock \emph{arXiv preprint arXiv:2104.09864}, 2021.

\bibitem[Tay et~al.(2022)Tay, Dehghani, Rao, Fedus, Abnar, Chung, Narang,
  Yogatama, Vaswani, and Metzler]{tay2022scale}
Yi~Tay, Mostafa Dehghani, Jinfeng Rao, William Fedus, Samira Abnar, Hyung~Won
  Chung, Sharan Narang, Dani Yogatama, Ashish Vaswani, and Donald Metzler.
\newblock Scale efficiently: Insights from pre-training and fine-tuning
  transformers.
\newblock In \emph{International Conference on Learning Representations}, 2022.

\bibitem[Vaswani et~al.(2017)Vaswani, Shazeer, Parmar, Uszkoreit, Jones, Gomez,
  Kaiser, and Polosukhin]{vaswani2017attention}
Ashish Vaswani, Noam Shazeer, Niki Parmar, Jakob Uszkoreit, Llion Jones,
  Aidan~N. Gomez, {\L}ukasz Kaiser, and Illia Polosukhin.
\newblock Attention is all you need.
\newblock In \emph{Advances in Neural Information Processing Systems},
  volume~30, 2017.

\bibitem[Wang et~al.(2017)Wang, Xiang, Cheng, and Yuille]{wang2017normface}
Feng Wang, Xiang Xiang, Jian Cheng, and Alan~L. Yuille.
\newblock {NormFace}: {L2} hypersphere embedding for face verification.
\newblock In \emph{Proceedings of the 25th ACM International Conference on
  Multimedia}, 2017.

\bibitem[Wang et~al.(2018)Wang, Wang, Zhou, Ji, Gong, Zhou, Li, and
  Liu]{wang2018cosface}
Hao Wang, Yitong Wang, Zheng Zhou, Xing Ji, Dihong Gong, Jingchao Zhou, Zhifeng
  Li, and Wei Liu.
\newblock {CosFace}: Large margin cosine loss for deep face recognition.
\newblock In \emph{Proceedings of the IEEE/CVF Conference on Computer Vision
  and Pattern Recognition (CVPR)}, 2018.

\bibitem[Wortsman et~al.(2024)Wortsman, Liu, Xiao, Everett,
  et~al.]{wortsman2023smallscale}
Mitchell Wortsman, Peter~J. Liu, Lechao Xiao, Katie Everett, et~al.
\newblock Small-scale proxies for large-scale transformer training
  instabilities.
\newblock In \emph{International Conference on Learning Representations}, 2024.

\bibitem[Xiao et~al.(2024)Xiao, Tian, Chen, Han, and
  Lewis]{xiao2024streamingllm}
Guangxuan Xiao, Yuandong Tian, Beidi Chen, Song Han, and Mike Lewis.
\newblock Efficient streaming language models with attention sinks.
\newblock In \emph{International Conference on Learning Representations}, 2024.

\bibitem[Yang et~al.(2021)Yang, Hu, Babuschkin, Sidor, Liu, Farhi, Ryder,
  Pachocki, Chen, and Gao]{yang2021tp5}
Greg Yang, Edward~J. Hu, Igor Babuschkin, Szymon Sidor, Xiaodong Liu, David
  Farhi, Nick Ryder, Jakub Pachocki, Weizhu Chen, and Jianfeng Gao.
\newblock Tuning large neural networks via zero-shot hyperparameter transfer.
\newblock In \emph{Advances in Neural Information Processing Systems},
  volume~34, pp.\  17084--17097, 2021.

\bibitem[Yates et~al.(2016)Yates, Akanni, Amode, Barrell, Billis,
  Carvalho-Silva, et~al.]{yates2016ensembl}
Andrew Yates, Wasiu Akanni, M.~Ridwan Amode, Daniel Barrell, Konstantinos
  Billis, Denise Carvalho-Silva, et~al.
\newblock Ensembl 2016.
\newblock \emph{Nucleic Acids Research}, 44\penalty0 (D1):\penalty0 D710--D716,
  2016.
\newblock \doi{10.1093/nar/gkv1157}.

\bibitem[Yates et~al.(2026)Yates, Austine-Orimoloye, Azov,
  et~al.]{yates2026ensembl}
Andrew~D. Yates, Olanrewaju Austine-Orimoloye, Andrey~G. Azov, et~al.
\newblock Ensembl 2026.
\newblock \emph{Nucleic Acids Research}, 54\penalty0 (D1):\penalty0
  D1053--D1060, 2026.
\newblock \doi{10.1093/nar/gkaf1239}.

\bibitem[Zhai et~al.(2023)Zhai, Likhomanenko, Littwin, Busbridge, Ramapuram,
  Zhang, Gu, and Susskind]{zhai2023entropy}
Shuangfei Zhai, Tatiana Likhomanenko, Etai Littwin, Dan Busbridge, Jason
  Ramapuram, Yizhe Zhang, Jiatao Gu, and Josh Susskind.
\newblock Stabilizing transformer training by preventing attention entropy
  collapse.
\newblock In \emph{International Conference on Machine Learning}, volume 202 of
  \emph{Proceedings of Machine Learning Research}, pp.\  40770--40803, 2023.

\bibitem[Zhang \& Sennrich(2019)Zhang and Sennrich]{zhang2019rmsnorm}
Biao Zhang and Rico Sennrich.
\newblock Root mean square layer normalization.
\newblock In \emph{Advances in Neural Information Processing Systems},
  volume~32, 2019.

\bibitem[Zhang et~al.(2019)Zhang, Zhao, Qiao, Wang, and Li]{zhang2019adacos}
Xiao Zhang, Rui Zhao, Yu~Qiao, Xiaogang Wang, and Hongsheng Li.
\newblock {AdaCos}: Adaptively scaling cosine logits for effectively learning
  deep face representations.
\newblock In \emph{Proceedings of the IEEE/CVF Conference on Computer Vision
  and Pattern Recognition (CVPR)}, 2019.

\end{thebibliography}
